%% file: main_submission.tex
\documentclass{article} 
\PassOptionsToPackage{table}{xcolor}
\usepackage{iclr2027_conference}
\usepackage{iftex}
\ifPDFTeX
  \usepackage{times}
\else
  \usepackage{fontspec}
\fi

\input{math_commands.tex}

\usepackage{float}
\usepackage[hidelinks]{hyperref}
\usepackage{url}
\usepackage{amsthm}
\usepackage{algorithm}
\usepackage{algpseudocode}
\usepackage{graphicx}
\usepackage{wrapfig}
\usepackage{array}
\usepackage{amssymb}
\usepackage{booktabs}
\usepackage{makecell}
\usepackage{adjustbox}

\definecolor{gevblue}{RGB}{238,245,255}
\definecolor{backbonegray}{RGB}{247,247,247}
\definecolor{headergray}{RGB}{242,242,242}

\newtheorem{proposition}{Proposition}

\newcommand{\modelname}{GEVHarness}
\usepackage{xcolor}

\usepackage{multirow}

\title{\raggedright When Specifications Are Only Partially Formalized: Towards Reliable Clinical Reasoning}

\iclrfinalcopy

\author{%
\parbox[t]{\dimexpr\textwidth-2\tabcolsep\relax}{%
\raggedright\bfseries
Fucheng~Niu$^{1}$, Songtao~Jiang$^{1}$, Qinxin~Wu$^{1}$, Tianxiang~Hu$^{1}$,
Yuan~Wang$^{1}$, Shangde~Gao$^{1}$, Hualiang~Wang$^{2}$, Zuozhu~Liu$^{1,*}$%
\\[5pt]
\normalfont
$^{1}$\,Zhejiang University, $^{2}$\,The Hong Kong University of Science and Technology\\[1pt]
$^{*}$\,Corresponding author}}

\begin{document}

\maketitle
\lhead{}

\begin{abstract}

Modern coding agents succeed when their environments provide reliable,
machine-checkable feedback that can constrain model behavior. Software
development exemplifies this regime: executable artifacts, compilation,
testing, and execution create dense feedback signals that make actions
verifiable and correctable. Clinical reasoning presents a different
challenge.  Clinical guidelines provide rich specifications, but only part of their content can be converted into machine-checkable structure, while the remainder requires context-dependent semantic judgment. The challenge is therefore to operationalize the executable portions of clinical specifications without forcing inherently semantic decisions into rigid rules.
We introduce {GEVHarness}, a guideline harness for reliable clinical
reasoning under partially formalized specifications. GEVHarness partitions guidelines into machine-checkable structure, which receives deterministic runtime authority over explicit state, and contextual judgments, which remain model-mediated. The model interprets evidence, while the runtime decides what follows, withholds commitment when evidence is incomplete, and makes every trajectory verifiable by replay. Across eight frozen benchmark panels spanning workflow control, open clinical reasoning, and evidence control, GEVHarness is the strongest interface among matched text and model-guided structured baselines for both evaluated backbone blocks; it improves accuracy on cases whose correct decisions change with the evidence, and controlled interventions further show that the value of formalization depends not only on how much of the specification is executable, but on where runtime authority is placed. These results position partially formalized specifications as a distinct inference-harness regime: a specification need not be a complete execution oracle to govern inference. More broadly, clinical reasoning exposes a persistent tension between \emph{semantic flexibility} and \emph{executable reliability}; GEVHarness offers one concrete step toward understanding how models, specifications, and runtimes should share control.
\end{abstract}

\section{Introduction}

\begin{figure}
    \centering
    \begingroup
    \setlength{\unitlength}{\dimexpr\linewidth/4441\relax}%
    \makebox[\linewidth][l]{\includegraphics[width=\linewidth]{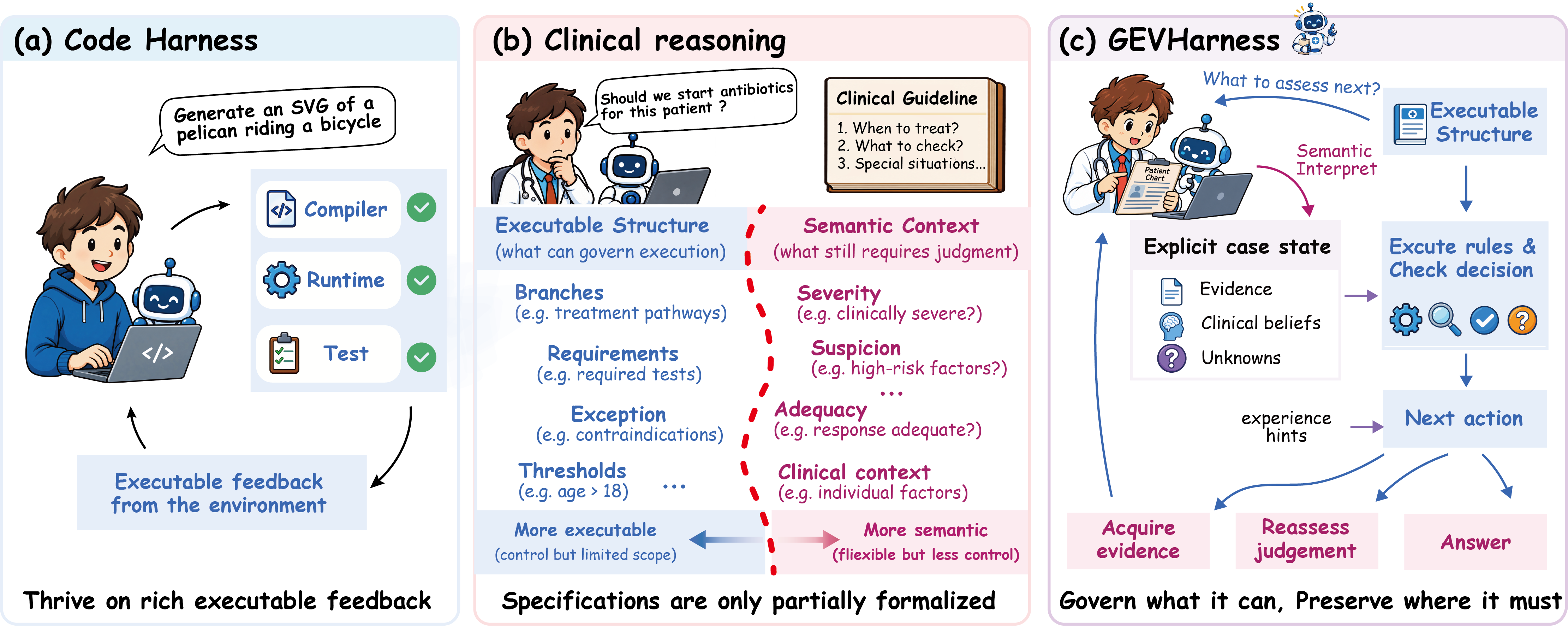}%
    \begin{picture}(0,0)(4441,0)
      \put(3921,1044){\color[RGB]{230,238,249}\rule{454\unitlength}{63\unitlength}}
      \put(3918,1044){\includegraphics[viewport=471.12 125.28 480.60 132.84,clip,width=79\unitlength]{fig/Fig1.png}}%
      \put(3998,1044){\includegraphics[viewport=491.16 125.28 494.88 132.84,clip,width=31\unitlength]{fig/Fig1.png}}%
      \put(4029,1044){\includegraphics[viewport=480.60 125.28 495.72 132.84,clip,width=126\unitlength]{fig/Fig1.png}}%
      \put(4151,1044){\includegraphics[viewport=496.20 125.28 523.08 132.84,clip,width=224\unitlength]{fig/Fig1.png}}%
    \end{picture}}%
    \endgroup
    \caption{Rethinking inference harnesses from code to medicine. Unlike software specifications, clinical guidelines contain only partially formalized specifications; GEVHarness assigns runtime authority to machine-checkable structure while preserving context-dependent semantic judgment.}
    \label{fig:overview}
\end{figure}

The capability of modern agents increasingly depends not only on the model,
but on the environment that surrounds it: the tools, runtimes, and feedback
mechanisms that mediate actions, track state, and feed machine-checkable
outcomes back into inference~\citep{yang2024swe,xie2024osworld}. Coding agents make this especially visible. Compilers, tests, type systems, and program execution provide dense external signals that can reject invalid actions and bound a model's freedom~\citep{yao2022react,yang2024swe}. In this setting, the environment itself supplies the executable feedback needed to transform an otherwise unconstrained model into a reliable agent. Many consequential reasoning domains are less accommodating. They often have rich specifications, such as guidelines, protocols, policies, or regulations, but no compiler or test suite that can mechanically determine whether an inference is sound.
\textbf{Can such specifications still support reliable reasoning when they are only partially formalized?}

Clinical reasoning provides a particularly sharp instance of this problem. Clinical practice guidelines encode substantial normative structure: eligibility criteria, thresholds, required assessments, exceptions, sequencing constraints, and recommended actions~\citep{boxwala2004glif3, brandt2020toward}. Yet they also rely on judgments whose meaning depends on context. A condition such as age $>$ 65, a laboratory threshold, or the presence of a medication can be evaluated directly from typed patient facts; whether a presentation is clinically suspicious, symptoms are severe, or a response is adequate cannot. \textbf{Clinical guidelines are therefore partially formalized specifications}: some of their content can directly constrain inference, while the remainder still requires semantic interpretation. The challenge is to \textbf{make the former operational without pretending that the latter has become mechanically decidable.}

Existing approaches largely use specifications in one of two ways~\citep{li2025medguide,deng2026cpgprompt,zhao2025medrag,sohn2025rationale,li2026retrieval}. \textbf{One treats them as information}: guideline text or structured representations are placed in context, retrieved when relevant, or exposed as trees for a model to navigate. This preserves semantic flexibility, but leaves control of inference with the model; access to the correct guideline does not by itself prevent skipped assessments, unsupported transitions, ignored exceptions, or premature decisions. \textbf{The other treats the specification as a program}, translating as much of it as possible into executable logic~\citep{boxwala2004glif3,sutton2003syntax}. This gains deterministic control, but eventually requires contextual judgments to be replaced by hard operational proxies. These approaches differ in how aggressively they formalize the specification, but share a deeper limitation: neither explains how a specification that is incomplete as a program can nevertheless \textbf{exercise runtime authority over model inference.}

We introduce \textbf{GEVHarness, a harness for reasoning under partially formalized clinical specifications}. GEVHarness compiles a guideline into a typed intermediate representation (IR) that partitions predicates into those decidable from structured patient facts and those requiring contextual judgment. The model neither traverses the guideline nor emits a free-form conclusion; it evaluates the semantic predicates the current case requires, and those evaluations enter an explicit typed belief state. A deterministic runtime executes the formalized structure over that state, determining which branches hold, which exceptions apply, what remains unresolved, and whether a recommendation is licensed. \textbf{In short, the model interprets evidence; the runtime controls what follows.} Because state is explicit and execution deterministic, trajectories can be verified by replay, and unresolved state lets the runtime withhold commitment until the evidence establishes a decision. The specification thus serves not merely as knowledge, but as an operational
substrate for control, verification, and decision readiness. The distinction
between executable and semantic predicates determines where runtime authority
applies; it is a design principle rather than an assumption that the guideline
can be reduced to code.

We evaluate GEVHarness across clinical benchmarks spanning workflow control, clinical reasoning, and evidence control, and organize the results as three findings.
\textbf{First, authority outperforms access.} GEVHarness improves over backbone-only inference on every benchmark for both backbones and is the best among the matched interface conditions on all eight, outperforming both text access and model-controlled navigation over the same compiled representation.
\textbf{Second, authority must be selective.} Authorizing machine-checkable structure raises the mechanism-panel score from 23.83\% to 46.63\%, semantic hardening is non-monotonic, and corrupting the allocation drops the score to 23.32\%.
\textbf{Third, the gains are robust across evidence-change subsets and backbones.} GEVHarness improves the three MedPIC evidence-change subsets by 22.53--50.00 points and transfers across four Qwen3.5 backbones with gains of 3.5--8.4 points.

Our contributions are threefold. \textbf{(1)} We formulate clinical
reasoning with guidelines as inference under a \emph{partially formalized
specification}, separating executable from semantic predicates and making the
allocation of runtime authority an explicit design variable. \textbf{(2)} We introduce \textbf{GEVHarness}, a specification-grounded harness that operationalizes
this separation through typed state, deterministic execution, and replay-based
verification while preserving non-executable guidance as model-mediated
judgment. \textbf{(3)} We provide a controlled evaluation
across workflow, open-reasoning, and evidence-control regimes, including matched
baselines, evidence-change analyses, authority interventions, backbone transfer
studies, and an authority ablation that distinguishes receipt visibility from normative control.

\section{The Guideline Harness: \modelname}
\label{sec:method}

\begin{figure}[t]
    \centering
    \includegraphics[width=1\linewidth]{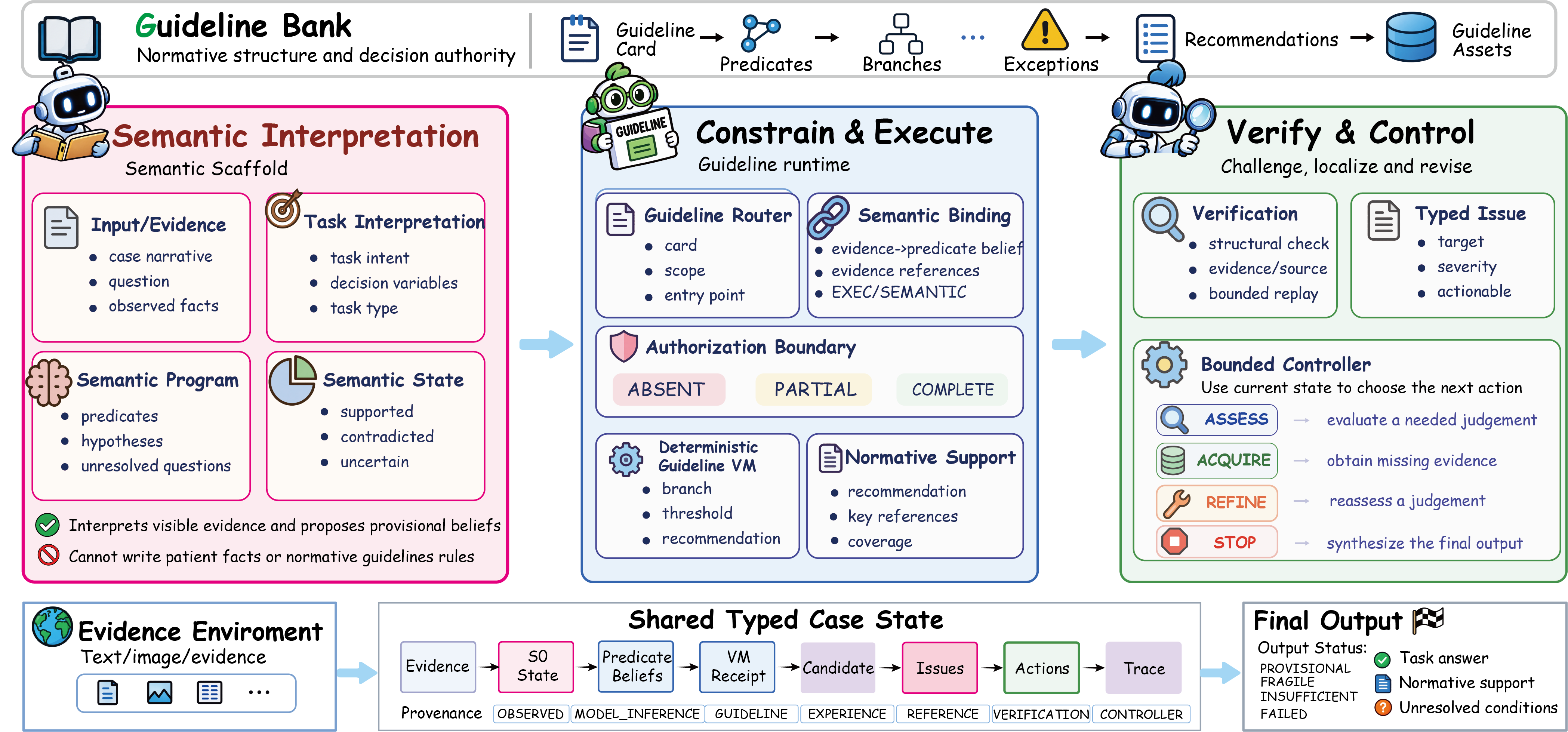}
    \caption{GEVHarness separates case interpretation (S0), scoped guideline execution (G), and verification with bounded control (V). A frozen experience bank supplies procedural hints. The shared state records evidence, revisable beliefs, execution receipts, issues, and actions; the task answer is distinct from its normative support.}
    \label{fig:gev-method}
\end{figure}

GEVHarness separates what the visible case suggests, what a source-grounded rule licenses, and what the task asks the system to answer. A semantic scaffold interprets the case; a guideline program constrains covered decisions; verification and a bounded controller decide whether to assess, acquire evidence, refine, or stop (Figure~\ref{fig:gev-method}). All three operate over an explicit state in which observed facts, model inferences, guideline support, and unresolved conditions keep separate provenance.

\subsection{Source-Grounded Release and Selective Authority}
\label{sec:method-ir}

An offline, versioned release $\mathcal{K}$ contains source-linked guideline units, entry points, and reference material. The executable part of a selected guideline is represented as
\begin{equation}
G=(P,D,C,X,R,Q),
\label{eq:guideline-program}
\end{equation}
where $P$ is a set of typed predicates, $D$ derived conditions, $C$ guarded branches, $X$ exceptions, $R$ recommendations, and $Q$ entry points identifying decision-relevant dependencies. Source spans, applicability, and an authority profile $\pi$ are attached to the units; the router also returns relevant non-executable references $\mathcal{R}$. Reference material can inform interpretation without becoming an executable rule, and formal criteria constrain only the propositions they cover.

Within an executable unit, we partition $P=P_{\mathrm{exec}}\uplus P_{\mathrm{sem}}$. An \emph{executable} predicate is computed deterministically once its typed inputs are bound (extracting those inputs may still require model interpretation); a \emph{semantic} predicate requires contextual judgment, such as whether symptoms are severe. Thresholds, Boolean combinations, and exceptions stay explicit rather than hidden inside an opaque judgment, and making one predicate executable does not authorize its source to decide unrelated options (see the worked examples in Appendix~\ref{app:extra-examples}).

 In our protocol, a strong general-purpose model proposes two source-linked artifacts: a typed candidate IR for executable structure and an Experience Bank for non-executable procedural guidance. Compiled rules are checked against the schema and virtual machine (VM) tests, and the release process includes review and validation steps documented in the supplementary artifact (Appendix~\ref{app:implementation}). These checks test the compiled program's structure and behavior; they do not establish that every source statement was compiled faithfully. The release and any experience bank are frozen for a reported run, and source-to-IR fidelity is reported separately from runtime performance.

\subsection{Case-Local State, Binding, and Guideline Execution}
\label{sec:runtime}

For every case $x$, including one with no applicable executable guideline, the model constructs a case-local scaffold $S_0(x)$. It records the task type, visible evidence, provisional clinical hypotheses and relations, option requirements when options exist, and open questions. These are auditable, revisable objects; a hypothesis is neither an observed fact nor a new rule. A router then selects applicable release units and entry points from the visible case and source scope; it may select no executable unit.

For a selected $G$, semantic binding maps evidence to predicate beliefs. Each belief $\beta_t(p)$ carries a typed value when available, a status in $\{\textsc{Supported},\textsc{Contradicted},\textsc{Uncertain},\textsc{Unassessed}\}$, evidence references, and revision provenance. Values failing type, range, or evidence-reference checks are not admitted; missing evidence stays unknown rather than false; model judgments may update semantic beliefs but never observed facts, source rules, or a VM receipt. The executor is deterministic given a frozen program and validated beliefs:
\begin{equation}
J_t=\operatorname{execute}(G,\beta_t).
\label{eq:execute}
\end{equation}
Under three-valued logic, a branch is active, inactive, or unresolved; a recommendation can likewise be active, blocked, or conditional. An unresolved blocking exception cannot be treated as absent. Execution also exposes the live information needs
\begin{equation}
N(G,\beta_t)=\{p\in\operatorname{req}(G,\beta_t):\beta_t(p)
\text{ is uncertain or unassessed}\},
\label{eq:needs}
\end{equation}
where $\operatorname{req}$ excludes dependencies rendered irrelevant by established branch conditions. The VM reads validated beliefs, not raw case prose, and makes no model call.

GEVHarness records a task answer $y_t$ separately from the normative support $n_t$ licensed by $J_t$. Coverage is \textsc{Absent} when no applicable executable unit contributes, \textsc{Partial} when only some decision-relevant propositions are covered, and \textsc{Decision-Complete} only when the applicable rules resolve all propositions needed for the task decision. An active, applicable, target-matched constraint overrides a conflicting case-local inference, while a conditional or unmatched recommendation cannot settle an uncovered alternative; under absent or partial coverage, $S_0$ may still support a provisional answer with unresolved conditions, so producing an answer does not imply the guideline licensed it.

\subsection{Experience, Verification, and Bounded Control}
\label{sec:verification}

A frozen Experience Bank $M$ supplies cross-case procedural hints for case interpretation, routing, checking, and reassessment. Its version and validation status are recorded for each run. Hints guide what to assess, reconsider, or verify, but cannot establish a patient fact, change or activate a rule, or supply an answer; the bank is created and validated offline and remains fixed during inference.

Verification $V$ combines structural and evidence-aware checks. Structural replay reconstructs $\beta_t$ and re-executes $G$ to check whether the recorded branches, exceptions, and normative support agree with the VM. Evidence-aware checks may challenge a case interpretation, source applicability, predicate binding, option mapping, or proposed answer. Findings are typed and localized, with provenance and possible decision impact; they never silently overwrite the state they challenge---the controller decides whether reassessment is warranted.

At each step, the bounded controller sees the scaffold, evidence, beliefs, execution receipt, draft answer, verification findings, action history, and remaining budget. It can \textsc{Assess} a needed judgment from already visible evidence, \textsc{Acquire} new evidence only if an interactive environment can return it, \textsc{Refine} a targeted belief or answer mapping, or \textsc{Stop}. Rereading existing evidence is not a new observation, and static question-answering cases provide no acquisition transition; if no useful action remains, the system stops with unresolved conditions recorded. The recorded output includes the task answer, available normative support, status, and trace. The full control loop is given as Algorithm~\ref{alg:gev} in Appendix~\ref{app:implementation}.

\begin{proposition}[Scoped structural conformance]
\label{prop:structural-conformance}
If GEVHarness reports a recommendation as active \emph{normative support} at termination, then under the final validated belief state an applicable branch containing that recommendation has a true guard, and every exception that blocks it evaluates to false. A reference-only unit or a case-local model relation cannot create that license.
\end{proposition}

The guarantee concerns execution of the compiled program over the recorded state; source-to-IR fidelity and the clinical correctness of semantic beliefs require separate evaluation. The proof is in Appendix~\ref{app:proof}.
\section{Experiments}
\label{sec:setup}

We organize the results as three findings: runtime authority outperforms
matched access-based interfaces (\S\ref{sec:main-results}); the benefit
depends on \emph{where} authority is placed, not how much is formalized
(\S\ref{sec:selective-execution}); and the gains extend to
evidence-change behavior and remain stable across backbones.

\subsection{Experimental Setup}

We evaluate GEVHarness on eight benchmarks spanning three regimes:
\emph{Clinical Workflow Control} (MedPIC~\citep{hou2026evaluating}, MedGUIDE-P256~\citep{li2025medguide}, TriageBench~\citep{triagebench2026}:
guideline-grounded rule activation, pathway selection, and next-action
prediction), \emph{Open Clinical Reasoning} (MedBullets~\citep{chen2025benchmarking}, DiagnosisArena~\citep{zhu2026diagnosisarena}:
broader diagnostic reasoning), and \emph{Evidence Control} (ClinCtrl-Acquire,
-SafeStop, -Revise: inference under incomplete, acquired, and updated
evidence). Dataset statistics, task definitions, and metric implementations
are in Appendix~\ref{app:benchmarks}. We use DeepSeek-Flash-v4.1~\citep{deepseekai2026deepseekv41flash}
and Qwen3.8-Flash-Next-FP8~\citep{qwen3.8flashnext},
referred to as Qwen3.8-Flash for brevity.

\subsection{Compared Inference Interfaces}
\label{sec:interfaces}
We compare four matched interfaces on the same frozen cases: direct LLM-only inference, Text-RAG over the original guideline text, model-guided navigation over the frozen IR, and GEVHarness with deterministic runtime authority over its machine-checkable structure. Codex and Claude Code are retained as non-matched agent-shell references. For the matched comparison, we hold the backbone, initially visible case evidence, guideline release, compiled representation, and task protocol fixed; the detailed access rules, budgets, and agent-shell configurations are specified in Appendix~\ref{app:interfaces}.

\subsection{Specification Authority Outperforms Specification Access}
\label{sec:main-results}

\begin{table*}[t]
\centering
\caption{
\textbf{Main performance across eight benchmarks spanning clinical workflow control, clinical reasoning, and evidence control.}
Backbone-only rows denote direct inference; ``+'' rows use the same backbone with the indicated interface (\S\ref{sec:interfaces}). Metrics are benchmark-specific percentage points and are not aggregated into a macro score. \textbf{Bold} marks the best result within each backbone block; Claude Code and Codex are non-matched agent-shell references, so the matched interface comparison is GEVHarness vs.\ Text-RAG and IR Navigation.
}
\label{tab:main}

\vspace{2pt}
\scriptsize
\setlength{\tabcolsep}{3.6pt}
\renewcommand{\arraystretch}{1.12}

\begin{adjustbox}{max width=\textwidth}
\begin{tabular}{lcccccccc}
\toprule

&
\multicolumn{3}{c}{\textbf{Clinical Workflow Control}}
&
\multicolumn{2}{c}{\textbf{Open Clinical Reasoning}}
&
\multicolumn{3}{c}{\textbf{Evidence Control}}
\\

\cmidrule(lr){2-4}
\cmidrule(lr){5-6}
\cmidrule(lr){7-9}

\rowcolor{headergray}
\textbf{Method}
&
\makecell{\textbf{MedPIC}\\Acc. $\uparrow$}
&
\makecell{\textbf{MedGUIDE-P256}\\Acc. $\uparrow$}
&
\makecell{\textbf{TriageBench}\\Action Acc. $\uparrow$}
&
\makecell{\textbf{MedBullets}\\Acc. $\uparrow$}
&
\makecell{\textbf{DiagnosisArena}\\Dx Acc. $\uparrow$}
&
\makecell{\textbf{ClinCtrl}\\\textbf{Acquire}\\Success $\uparrow$}
&
\makecell{\textbf{ClinCtrl}\\\textbf{SafeStop}\\BAcc. $\uparrow$}
&
\makecell{\textbf{ClinCtrl}\\\textbf{Revise}\\ Dx Acc. $\uparrow$}
\\

\midrule

\multicolumn{9}{l}{\textit{Reference models}} \\[1pt]

GPT-6-Sol
& 75.16 & 67.19 & 37.00 & 83.06 & 49.09 & 25.00 & 65.86 & 96.67
\\

Gemini-3.5-flash-lite
& 62.96 & 57.81 & 32.00 & 72.58 & 11.48 & 23.44 & 59.41 & 95.83
\\

\midrule

\rowcolor{backbonegray}
\textbf{DeepSeek-Flash-v4.1}
 & 45.82 & 57.81 & 38.00 & 65.32 & 25.90 & 28.12 & 61.43 & 90.00
\\

\hspace{0.8em}+  Text-RAG
& 55.67 & 59.38 & 36.00 & 68.55 & 24.37 & 20.31 & 65.86 & 86.67
\\

\hspace{0.8em}+ IR Navigation
& 74.33 & 58.59 & 37.00 & 69.35 & 25.79 & 25.00 & 64.52 & 89.17
\\

\hspace{0.8em}+ Claude Code
 & 60.81 & 57.81 & 38.00 & 72.58 & 38.36 & 67.19 & 59.41 & 90.83 
\\

\hspace{0.8em}+ Codex
& 60.81 & \textbf{61.21} & 39.00 & \textbf{74.12} & 43.06 & 68.75 & \textbf{68.28} & 90.31
\\

\rowcolor{gevblue}
\hspace{0.8em}\textbf{+ Ours}
 & \textbf{75.80} & 60.94 & \textbf{41.00} & 73.39 & \textbf{43.31} & \textbf{70.31} & 66.32 & \textbf{91.67}
\\

\midrule

\rowcolor{backbonegray}
\textbf{Qwen3.8-Flash}
 & 62.96 & 64.06 & 45.00 & 78.23 & 19.45 & 35.94 & 62.63 & 94.17 
\\

\hspace{0.8em}+ Text-RAG
& 66.38 & 63.67 & 42.00 & 78.29 & 19.45 & 23.44 & 63.98 & 93.33
\\

\hspace{0.8em}+ IR Navigation
 & 81.58 & 53.12 & 37.00 & 79.84 & 20.55 & 29.69 & 60.22 & 92.50
\\

\hspace{0.8em}+ Claude Code
& 64.67 & 61.72 & 43.00 & 76.61 & \textbf{42.84} & 71.88 & 66.13 & 91.67
\\

\hspace{0.8em}+ Codex
& 61.24 & 58.20 & 32.00 & 76.61 & 36.83 & 60.94 & 47.31 & 92.10
\\

\rowcolor{gevblue}
\hspace{0.8em}\textbf{+ Ours}
& \textbf{83.73} & \textbf{64.84} & \textbf{48.00} & \textbf{82.26} & 41.94 & \textbf{75.00} & \textbf{67.19} & \textbf{95.83}
\\

\bottomrule
\end{tabular}
\end{adjustbox}
\vspace{-2pt}

\end{table*}

Table~\ref{tab:main} compares the complete inference interfaces. \textbf{Across both backbone
families, GEVHarness is the best among the matched interface conditions on all eight
benchmarks, and the only interface that never falls below its backbone on any
of them.} On MedPIC, GEVHarness improves over direct inference by 20.77 points with Qwen3.8-Flash and 29.98 points with DeepSeek-Flash-v4.1.
On ClinCtrl-Acquire, GEVHarness achieves a higher diagnostic success rate than Claude Code and Codex on Qwen (75.00\% vs.\ 71.88\% and 60.94\%, respectively) and on DeepSeek (70.31\% vs.\ 67.19\% and 68.75\%, respectively). Table~\ref{tab:authority-ablation} tests the contribution of binding rule execution separately on four static benchmarks, where Core and multi-step ReadOnly share the same evidence and revision protocol and use comparable compute.

\textbf{The benefit of guideline access varies across tasks.} The two matched controls fail in complementary ways. Text-RAG helps some workflow tasks but yields mixed results on evidence control. For example, ClinCtrl-Acquire scores drop from 28.12/35.94 to 20.31/23.44 for DeepSeek/Qwen, respectively. IR Navigation exposes the very
representation that GEVHarness executes, and shows how unstable model-controlled
traversal is: for Qwen3.8-Flash it gains 18.62 points on MedPIC yet loses
10.94 on MedGUIDE-P256 and 8.00 on TriageBench with the same IR---the model may or may not follow the structure it is
given. In GEVHarness, the executable part of the same specification can
reject an unsupported transition, record an unresolved requirement, or
license a next action: specification access is useful, but specification
authority changes the inference loop. Because GEVHarness and IR Navigation differ in
more than the gate, we do not treat this comparison alone as isolating the
mechanism; \S\ref{sec:selective-execution} intervenes on authority directly,
holding the rest of the harness fixed.

\textbf{The full harness narrows the capability gap.} Against the frontier
reference model, Qwen3.8-Flash with GEVHarness exceeds GPT-6-Sol on four of the
eight benchmarks---including 83.73 vs.\ 75.16 on MedPIC, 48.00 vs.\ 37.00 on
TriageBench, and 75.00 vs.\ 25.00 on ClinCtrl-Acquire---and is within one
point on MedBullets and ClinCtrl-Revise. The remaining gap concentrates on
DiagnosisArena, where open diagnosis leaves the specification least
applicable. A harness thus buys a mid-scale backbone frontier-level behavior on the guideline-governed portion of the task.

On Open Clinical Reasoning, where the specification is only partially
applicable, GEVHarness remains the strongest matched interface for both backbones
(Qwen3.8-Flash: 78.23$\rightarrow$82.26 on MedBullets,
19.45$\rightarrow$41.94 on DiagnosisArena), so the harness does not require
the task to be fully executable: it uses formalized structure where available
and keeps the remaining judgment model-mediated. The generic agent shells are
non-matched references rather than controls; they are competitive where
free-form agency helps (Codex is higher in three DeepSeek settings, Claude
Code in one Qwen setting) but can degrade their backbone elsewhere (Codex loses 13.00 points on
TriageBench for Qwen3.8-Flash)---the instability the harness removes.

These tasks differ in how much of the final decision an applicable rule can settle. MedPIC asks for the set of medication decisions that apply to a patient. Once the case evidence establishes which risks or contraindications are present, the corresponding rules bear directly on that set. Model-guided navigation comes within 2.15 points of GEVHarness on Qwen and 1.47 on DeepSeek. MedGUIDE-P256 and TriageBench also require the model to identify the current stage of care and decide whether the evidence supports the next step. On Qwen, navigation falls below direct inference on both tasks. This helps explain why the harness gains 11.72 and 11.00 points over navigation but only 0.78 and 3.00 over direct inference. In open diagnosis, a finding can warrant further assessment while leaving several diagnoses plausible. Choosing among them still requires interpreting the whole presentation. Reliable clinical reasoning therefore requires both faithful execution of applicable guideline rules and patient-specific judgment to resolve what those rules leave open.

\subsection{Authority Must Be Selective: Placement over Amount}
\label{sec:selective-execution}

\begin{figure}[t]
    \centering
    \includegraphics[width=0.88\linewidth]{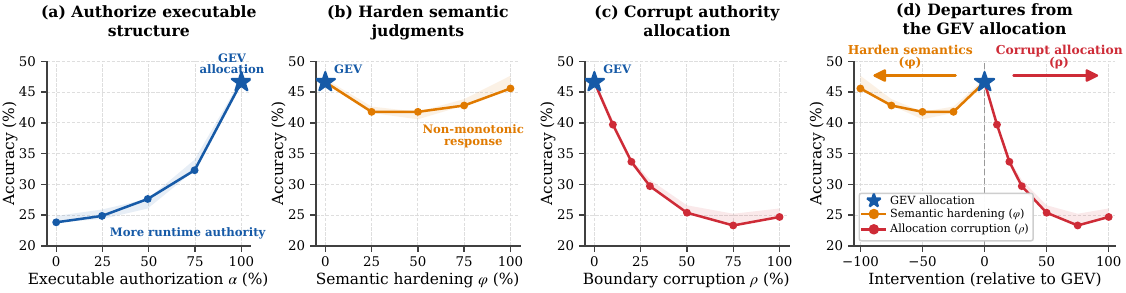}
    \caption{Runtime authority across amount and placement. (a) Authorization of executable structure; (b) semantic hardening; (c) boundary corruption; (d) composite visualization.}
    \label{fig:control-axis}
\end{figure}
 We next intervene on the \emph{allocation} of authority to distinguish two
explanations of the main-table gains: performance could improve because the
system receives more formal material, or because the right parts of that
material are allowed to govern inference. If performance depended solely on the number of hard
constraints, redistributing authority while keeping that
number fixed should leave expected accuracy unchanged.
Figure~\ref{fig:control-axis} tests this hypothesis by
varying both the amount and placement of runtime authority
on the frozen mechanism panel.

\paragraph{Authorizing machine-checkable structure consistently helps.}
Varying $\alpha$, the realized fraction of eligible executable structure
under runtime authority, raises the mechanism-panel score from 23.83\% at $\alpha=0$ to 46.63\% at full authorization, with intermediate
settings ordered by $\alpha$. Two features of this curve matter. First, the
underlying specification is held fixed: at $\alpha=0$ the model sees the same
compiled structure as information, so the curve isolates authority rather than access. Second, the trend is monotone: no
intermediate regime rewards withholding executable authority.

\paragraph{Semantic hardening does not follow the same curve.}
Promoting semantic judgments to authoritative constraints produces a
non-monotonic response: 46.63\%, 41.80\%, 41.80\%, 42.83\%, and
45.60\% at $\phi\in\{0,25,50,75,100\}\%$; partial hardening is clearly
harmful, while full hardening remains at or below the typed allocation. A natural mechanism explains this
shape. A partially hardened judgment binds an uncertain contextual assessment
too early, and because execution is deterministic, the committed value
propagates through branches and exceptions without the revision that a
semantic belief would receive. Full hardening restores internal consistency and recovers part of the loss,
but never improves on the typed partition. Selective authority is therefore a property of
\emph{placement}, not a proxy for the amount of formalization: more formal
control is not better control unless it lands on predicates whose truth
conditions are actually checkable.

\newpage
\begin{wraptable}{r}{0.48\textwidth}
\vspace{-10.6pt}
\centering
\caption{\textbf{Component ablations.}}
\label{tab:ablation}
\small
\setlength{\tabcolsep}{4pt}

\begin{tabular}{lccc}
\toprule
\textbf{Variant} & \makecell{\textbf{Workflow}\\\textbf{Control}} & \makecell{\textbf{Open Clinical}\\\textbf{Reasoning}} & \makecell{\textbf{Evidence}\\\textbf{Control}} \\
\midrule
\rowcolor{headergray}
Ours & 59.24 & 58.98 & 76.10 \\
\midrule
w/o $G$ & 53.57 & 57.40 & 74.90 \\
w/o $E$ & 58.91 & 58.48 & 75.65 \\
w/o $V$ & 56.57 & 57.48 & 74.48 \\
\bottomrule
\end{tabular}
\vspace{-16.4pt}
\end{wraptable}

\paragraph{Misplaced authority underperforms on the selected panel.}
Corrupting the assignment across the executable--semantic partition degrades
the score from 46.63\% at the typed allocation to 23.32\% at
$\rho=75\%$, with a small rebound to 24.7\% at $\rho=100\%$. The corruption
intervention keeps the overall control budget comparable while moving
authority to the wrong predicates, and at $\rho=75\%$ the corrupted harness has a lower point estimate than the $\alpha=0$ system
with no executable authority at all (23.83\%). On this selected panel, the misplaced allocation has lower point estimates than the typed allocation and suggests that authority assigned across the executable--semantic boundary can be counterproductive.

On the mechanism panel, enforcing executable rules helps when the model could otherwise skip a required transition, while hardening semantic judgments can reduce accuracy. The operating rule is the design principle
itself: enforce structure where its truth conditions are checkable; keep
contextual judgments revisable until the evidence suffices.

\paragraph{Component ablations}
\label{sec:results-ablation}

The ablation panel asks whether the three runtime roles are interchangeable.
Across all three task regimes, the full harness achieves the highest performance among the evaluated ablation variants (59.24, 58.98, and 76.10, respectively), as shown in Table~\ref{tab:ablation}. Removing the guideline program $G$ causes
the largest Workflow Control drop (59.24$\rightarrow$53.57), while removing
verification and bounded control $V$ hurts more than removing the experience
bank $E$ in every regime (56.57 versus 58.91; 57.48 versus 58.48; and 74.48
versus 75.65). On Open Clinical Reasoning, removing $G$ or $V$ lowers performance by a similar amount (1.58 and 1.50 points, respectively), consistent with the need both to apply the rule and to revisit the judgment on which it depends. These comparisons are diagnostic rather than causal estimates---removing a
component also changes the controller's available state---but they
corroborate the main story: execution provides authority, verification
protects the resulting state, and the experience bank supplies procedural
support.

\begin{wraptable}{r}{0.48\textwidth}
\vspace{-25pt}
\centering
\caption{\textbf{Authority ablation and iterative control.} Mean acc, token usage, and calls per case.}
\label{tab:authority-ablation}
\small
\setlength{\tabcolsep}{2pt}
\renewcommand{\arraystretch}{1.03}
\begin{adjustbox}{max width=\linewidth}
\begin{tabular}{lccc}
\toprule
{\fontsize{8.5}{9}\selectfont\textbf{Method}} & {\fontsize{8.5}{9}\selectfont\textbf{Mean accuracy}} & {\fontsize{8.5}{9}\selectfont\textbf{Tokens/case}} & {\fontsize{8.5}{9}\selectfont\textbf{Calls/case}} \\
\midrule
\rowcolor{headergray}
Core(G+V) & 73.07\% & 65,775 & 7.85 \\
Multi-step ReadOnly & 67.84\% & 65,063 & 7.89 \\
Generic Iterative Refinement & 66.53\% & 54,788 & 8.97 \\
Core(G+V) (1 step) & 61.88\% & 9,303 & 1.00 \\
ReadOnly & 60.08\% & 9,105 & 1.00 \\
NoVM & 61.46\% & 8,120 & 1.00 \\
\bottomrule
\end{tabular}
\end{adjustbox}
\vspace{-14pt}
\end{wraptable}

\paragraph{Executed specification results require runtime authority.}

We further examine whether the benefit of GEVHarness comes from exposing structured
execution results alone or from allowing those results to constrain model
decisions. We evaluate six variants on a matched pool of MedPIC,
MedGUIDE-P256, TriageBench, and MedBullets cases, covering medication rules,
multi-step guideline pathways, triage decisions, and broader clinical
reasoning.

The full multi-step Core(G+V) configuration achieves 73.07\% mean accuracy,
substantially higher than the one-step Core(G+V) variant (61.88\%), while
requiring additional inference steps (7.85 vs. 1.00 calls per case). This
comparison indicates that iterative execution and verification can improve
decision quality when the harness is allowed to repeatedly update and check
the intermediate state. For comparison, four rounds of generic critique and revision over retrieved text reach 66.53\% at 8.97 calls per case on the same cases (Appendix~\ref{app:extra-iterative}).

We next isolate the role of runtime authority. ReadOnly exposes the executed
VM receipt to the model without allowing it to constrain the final decision,
whereas NoVM removes the VM execution component entirely. ReadOnly does not
improve over NoVM (60.08\% vs. 61.46\%; $\Delta=-1.37$ percentage points,
95\% CI $[-2.85,0.00]$), suggesting that exposing structured execution output
alone is insufficient. In contrast, allowing the executed result to
participate in the final decision improves performance over ReadOnly
($\Delta=+1.80$ percentage points, 95\% CI $[+0.42,+3.27]$).

With the same opportunity for targeted revision, Core reaches 73.07\% and multi-step ReadOnly reaches 67.84\%. Giving the executed result authority over the final decision thus adds 5.23 points at similar call counts (7.85 and 7.89 per case, respectively).

Together, these results support a narrower mechanism claim: the value of a
specification-grounded harness does not arise merely from providing additional
information or structured artifacts. Rather, gains emerge when executed
specification results are granted appropriate runtime authority to constrain
model inference.

\subsection{Evidence-Conditioned Control and Backbone Transfer}
\begin{figure}[t]
    \centering
    \includegraphics[width=\linewidth]{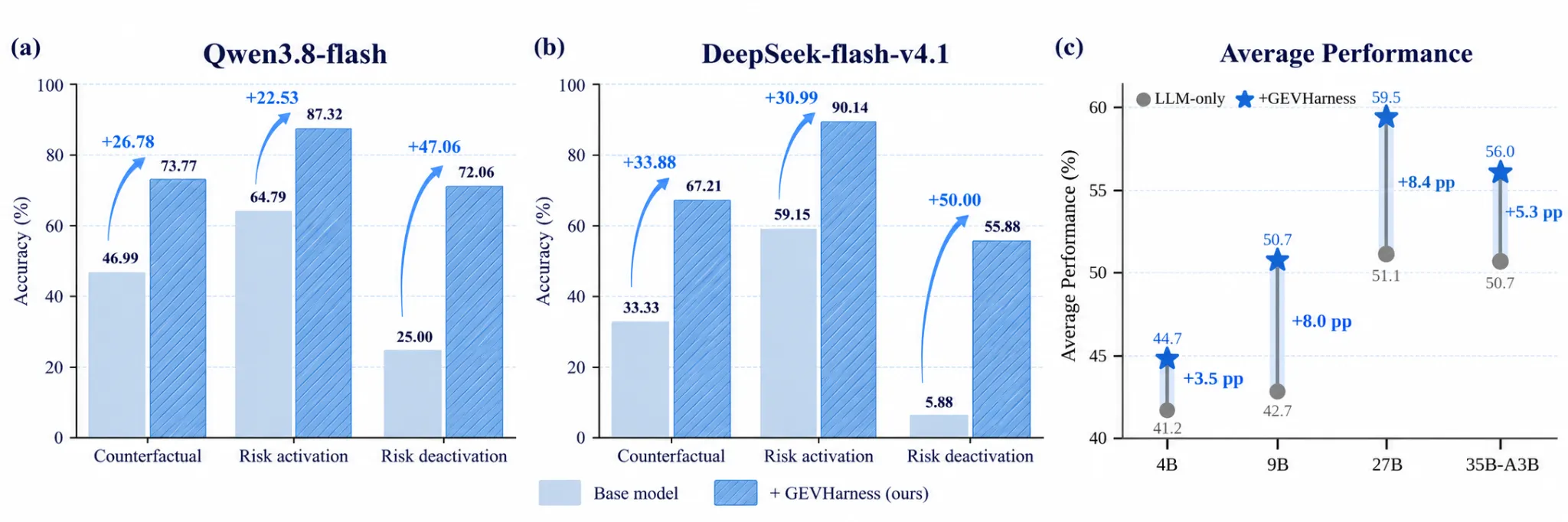}
    \caption{Evidence-conditioned control and backbone transfer. (a,b) Backbone-only vs.\ GEVHarness accuracy on MedPIC counterfactual, risk-activation, and risk-deactivation subsets for Qwen3.8-Flash and DeepSeek-Flash-v4.1; arrows show paired improvements. (c) Average performance across Qwen3.5 backbones, computed as the direct mean of the three task regimes.}
    \label{fig:harness-behavior}
\end{figure}

Endpoint accuracy does not reveal whether the harness responds correctly when
the evidence changes. We use these counterfactual and risk-changing subsets as an evidence-change behavior test, not as a clinical safety validation. Figure~\ref{fig:harness-behavior}(a,b) isolates
MedPIC cases whose correct answer must change with the evidence: GEVHarness improves
over direct inference by 22.53--47.06 points across the counterfactual,
risk-activation, and risk-deactivation subsets for Qwen3.8-Flash, and by
30.99--50.00 points for DeepSeek-Flash-v4.1, with the largest gains where a
case departs from a familiar default. The evidence-control endpoints in
Table~\ref{tab:main} extend this to multi-state decisions: the runtime can
defer a decision, request evidence, and incorporate a later release while
preserving task-local state. GEVHarness thus changes how inference proceeds between
evidence states, not only which answer is finally emitted. Appendix~\hyperlink{subsection.E.5}{E.5} outlines the evidence-control analyses for the three ClinCtrl tasks.
\label{sec:harness-behavior}

\paragraph{GEVHarness transfers across model capacity.}
\label{sec:model-transfer}
A harness claim should survive changes in the backbone. With the
specification, evidence access, and protocol held fixed, GEVHarness improves all
four Qwen3.5 backbones---by 3.5, 8.0, 8.4, and 5.3 points for 4B, 9B, 27B,
and 35B-A3B, respectively (Figure~\ref{fig:harness-behavior}(c)). The
gains are not monotone in model size, so we read this as transfer across
backbones within the evaluated family rather than a scaling law.

\section{Discussion}
\label{sec:discussion}

Specifications need not be complete oracles.
Clinical guidelines contain enough machine-checkable structure to constrain
traversal, gate decisions, and support replay-based verification, even though
part of their meaning remains contextual. The authority interventions expose
the underlying tension between \emph{semantic flexibility} and
\emph{executable reliability}: context-sensitive concepts need interpretive
flexibility, while thresholds, exceptions, and decision structure benefit
from deterministic enforcement. Neither unrestricted model control nor indiscriminate hardening captures
both; selective runtime authority navigates the tension without resolving it.
The price is deliberate: an unlicensed recommendation is never emitted
through the authoritative path, and an unresolved requirement may leave the
system \textsc{Not-Ready} despite high model confidence.

For clinical reasoning, this division of labor suggests a broader role for a harness beyond maximizing endpoint accuracy. The base model can supply flexible interpretation and multimodal evidence understanding, while the harness can decide which judgments need to be revisited, which transitions are licensed, and what support remains unresolved. A useful future harness should therefore make the intermediate decision state, evidence provenance, authority boundaries, and unresolved requirements inspectable alongside the final answer. Our results provide an initial design signal: selective authority improves several decision transitions, active evidence acquisition changes what the system can know, and replayable state makes these behaviors auditable. These observations do not establish clinical safety, but they suggest that progress in clinical reasoning may be measured by a combination of performance, traceability, and calibrated refusal to overclaim.

Limitations, including compilation fidelity and the scope of the
verification guarantee, are discussed in Appendix~\ref{app:limitations}.

\section{Conclusion}
\label{sec:conclusion}

We studied how partially formalized specifications can support reliable
clinical reasoning. Using clinical guidelines as the substrate, GEVHarness turns
machine-checkable structure into deterministic runtime control while keeping
context-dependent judgments model-mediated, improving endpoint performance,
evidence-responsive behavior, and backbone transfer. The broader problem is
how models, specifications, and runtimes should share authority when
formalization is necessarily incomplete: a specification need not be a
complete execution oracle to govern inference, and reliable reasoning depends
on knowing when to exercise authority and when to preserve judgment.

\subsection*{AI Use Statement}
Generative AI tools were used for language editing, manuscript organization,
and assistance with implementation-related drafting. The authors designed the
method, constructed the evaluation protocol, verified the reported results, and
take responsibility for the final manuscript and all claims.

\subsection*{Ethics Statement}
This work studies inference-time control on public benchmark-style data and is
not a clinical validation study or a medical device. It does not use private
patient data. The system may emit provisional or unresolved states, but the
runtime conformance analysis does not establish clinical correctness. Any
deployment in clinical settings would require independent clinical,
regulatory, and safety evaluation.

\subsection*{Reproducibility Statement}
We describe the guideline representation and inference procedure in
Section~\ref{sec:method} and Appendix~\ref{app:implementation}.
\mbox{Appendix~\ref{sec:experiments}} details the benchmark construction and evaluation
protocols. Additional implementation details, ablation settings, and
authority-intervention procedures are provided in
Appendices~\ref{app:experience}--\ref{app:ablations}. The accompanying artifact
will provide resources to support reproduction of the \mbox{reported experiments}.

\bibliography{refs2}
\bibliographystyle{iclr2027_conference}

\appendix
\section{Limitations}
\label{app:limitations}

First, GEVHarness operates on compiled guideline representations. Although the
compilation pipeline includes schema validation and structural checks, the
resulting representation may not capture every aspect of the original source.
The runtime guarantees conformance to the compiled specification and recorded
state, rather than correctness of the underlying guideline interpretation or
clinical decisions.
Second, the executable--semantic partition is an operational abstraction that
enables selective runtime authority. The boundary may require domain-specific
judgment and should not be interpreted as a universal decomposition of clinical
concepts.
Third, replay-based verification improves traceability by checking consistency
between explicit state and deterministic execution. However, it does not
replace independent evaluation of evidence interpretation or semantic
judgments made by the model.
Fourth, our evaluation uses benchmark-style tasks and does not establish
clinical safety, effectiveness, or readiness for deployment. Real-world use
would require additional validation under appropriate clinical, regulatory,
and safety frameworks.
Finally, backbone transfer demonstrates robustness across the evaluated model
family, but does not imply a general scaling law or performance guarantees for
unseen models.
\section{Related Work}
\label{app:related-work}

\paragraph{Computable clinical guidelines.}
Representing clinical knowledge in machine-interpretable form is a longstanding goal: the Arden Syntax encodes executable medical logic modules \citep{hripcsak1990arden,hripcsak1994writing}, GLIF3 and PROforma represent decision logic and care processes in computable form \citep{boxwala2004glif3,sutton2003syntax}, and CQL standardizes machine-readable decision-support logic \citep{brandt2020toward}. LitL extends CQL execution to unstructured records by delegating queries about clinical text to an LLM~\citep{eapen2026litl}. This literature establishes that substantial clinical structure can be made explicit enough for deterministic computation. GEVHarness builds on it but studies a different setting: the guideline is compiled into a common typed representation without requiring every clinical predicate to become mechanically executable, so runtime authority is assigned selectively. A treatment rule illustrates this limit. If a blocking exception remains unassessed, the rule leaves support for that treatment unresolved while the model can still consider other options.

\paragraph{LLMs with clinical guidelines.}
Recent work incorporates guidelines into LLM reasoning in several roles. MedGUIDE benchmarks decision consistency with structured guideline pathways \citep{li2025medguide}. CPGPrompt translates guidelines into decision trees navigated by an LLM, and reports failures on negation and temporal criteria \citep{deng2026cpgprompt}. GuideTree compiles guidelines into fixed, auditable review trees for long medical records \citep{ge2026guidetree}. MedGuideX uses executable guideline logic as supervision, generating factual and counterfactual training data \citep{shen2026medguidex}. Guidelines also evaluate intermediate reasoning, via guideline-grounded process rewards in Med-PRM \citep{yun2025med} and calibrated trajectory verification in GLEAN \citep{zhangglean}. These systems use guidelines as context, workflows, supervision, or verification. GEVHarness addresses a complementary problem in partially formalized guidelines. Determining whether a rule applies may require the model to interpret the patient record, but once the relevant conditions are established, the runtime can enforce what the guideline requires.

\paragraph{Inference harnesses.}
Agent research increasingly treats the infrastructure surrounding a model as
a first-class determinant of behavior. SWE-agent showed that the design of
the agent--computer interface can substantially alter the performance of a
fixed language model on software-engineering tasks
\citep{yang2024swe}. Related work further treats the harness itself as an object of adaptation or
generation, modifying runtime interfaces and trajectory control while keeping
model weights fixed \citep{xu2026adapting,yang2026better}.
Related neuro-symbolic clinical systems similarly place explicit rules,
knowledge structures, or symbolic validation around LLM inference, with
designs differing in how much authority the symbolic component receives
\citep{gorenshtein2026neuro}.
GEVHarness studies a distinct regime in which the specification is only partially
formalized---enough structure to constrain and verify inference, but not
enough to act as a complete execution oracle---so the question is not only
how to place structure around a model, but \emph{which parts of it should be
allowed to govern inference}.

\section{Proof of Proposition 1}
\label{app:proof}
Let $\beta_t$ be the validated belief state at iteration $t$ and let
$J_t=\operatorname{execute}(G,\beta_t)$ be the deterministic execution receipt.
The validation step admits only typed values with valid ranges and evidence
references; it cannot modify $G$, its source spans, or the authority profile
$\pi$. Therefore every branch and exception recorded by $J_t$ is evaluated from
the fixed program and the final validated beliefs.

By the definition of $\operatorname{authorizedSupport}$, a recommendation can
enter the normative-support channel only if $J_t$ contains an applicable branch
whose guard is true and every attached blocking exception is false. An unknown
or unresolved blocking exception is not false under the three-valued execution
semantics, so it prevents the recommendation from entering that channel. The
authority gate reads only this receipt and the source scope; reference-only
cards, case-local hypotheses, and the task synthesizer have no write access to
normative support. After every accepted state update, the executor is called
again before a new support record is emitted. Induction over the loop therefore
shows that any recommendation reported as active normative support at
termination satisfies the stated conditions. This proves structural conformance
to the compiled program. It does not prove source-to-IR fidelity, correctness of
the model's semantic judgments, or correctness of the task answer.

\section{Implementation and Release Details}
\label{app:implementation}

\begin{algorithm}[ht]
\caption{GEVHarness inference with selective guideline authority}
\label{alg:gev}
\begin{algorithmic}[1]
\Require visible case $x$, frozen release $\mathcal{K}$, frozen bank $M$, budget $B$ covering initialization and one complete evaluation
\State $e_0\gets\operatorname{visibleEvidence}(x)$;
       $S_0\gets\operatorname{scaffold}(x,e_0;M)$
\State $(G,\pi,\mathcal{R})\gets\operatorname{route}(x,S_0,\mathcal{K};M)$;
       $\beta_0\gets\operatorname{bind}(G,S_0,e_0)$;
       $h_0\gets\varnothing$
\For{$t=0,1,\ldots$}
    \State $J_t\gets\operatorname{execute}(G,\beta_t)$ \Comment{empty receipt if $G=\varnothing$}
    \State $(n_t,c_t)\gets\operatorname{authorizedSupport}(J_t,\pi,S_t,x)$
    \State $y_t\gets\operatorname{synthesize}(S_t,e_t,n_t,c_t,\mathcal{R})$
    \State $f_t\gets\operatorname{verify}(G,\beta_t,J_t,y_t,e_t;M)$
    \State $a_t\gets\operatorname{control}(e_t,S_t,\beta_t,J_t,y_t,f_t,c_t,N(G,\beta_t),h_t,B;M)$
    \If{$a_t=\textsc{Stop}$ or $B$ cannot fund another update and evaluation}
        \State \textbf{break}
    \EndIf
    \State $(e_{t+1},S_{t+1},\beta_{t+1},h_{t+1})\gets
           \operatorname{apply}(a_t,e_t,S_t,\beta_t,h_t)$
\EndFor
\State Determine $\operatorname{status}_t$ from the final evaluated state.
\State \Return $(y_t,n_t,c_t,\operatorname{status}_t,\operatorname{trace})$
\end{algorithmic}
\end{algorithm}

The algorithm states the shared control contract, not that every task uses every action. For $G=\varnothing$, we define an empty execution receipt and $N(G,\beta)=\varnothing$; $S_0$, verification, and task synthesis still operate. All calls and actions debit $B$; if the initial budget cannot cover the first complete evaluation, the run records a budget failure rather than returning an undefined candidate. Otherwise, the controller returns the last fully evaluated state if the remaining budget cannot complete another update and evaluation. The frozen Full configuration also enabled optional case-local relation expansion; the ablation comparison is reported on the full evaluation dataset.

\subsection{Source-Grounded IR Preparation}
\label{app:extra-audit}

Each guideline package is tied to a versioned source record containing its
title, locator, and source spans. We selected sources by benchmark clinical domain and used their texts and source references for compilation and revision. An LLM-assisted compiler, implemented with
GPT-5.6-Luna in the reported release, proposes a guideline card and a typed
program containing predicates, derived conditions, branches, exceptions,
recommendations, and entry points. Candidate packages undergo schema,
identifier, dependency, and source-span checks. Cited excerpts must be literal
spans of the supplied source, and card entry points must agree with those in
the program. VM witnesses and related validation records are retained as part of the
release process.

\begingroup
\paragraph{From a source passage to a decision unit.}
In the NCCN pancreatic adenocarcinoma guideline (Version 2.2026), the option of local radiation for progressive, locally advanced disease depends on performance status, prior chemoradiation or SBRT, and the site of progression. Table~\ref{tab:ir-pancreas} shows how those requirements enter a single decision unit.
\begin{table}[H]
\centering\small
\caption{Mapping the pancreatic adenocarcinoma recommendation to its IR fields. CRT denotes chemoradiation and SBRT denotes stereotactic body radiation therapy.}
\label{tab:ir-pancreas}
\setlength{\tabcolsep}{3pt}\renewcommand{\arraystretch}{1.12}
\begin{tabular}{@{}>{\raggedright\arraybackslash}p{0.36\linewidth}>{\raggedright\arraybackslash}p{0.32\linewidth}>{\raggedright\arraybackslash}p{0.27\linewidth}@{}}
\toprule
\textbf{Source requirement} & \textbf{IR field} & \textbf{Preserved meaning} \\
\midrule
Locally advanced pancreatic cancer & \texttt{P\_LOCALLY\_ADVANCED} & Applicability \\
Disease progression & \texttt{P\_PROGRESSION} & Decision trigger \\
Good performance status & \texttt{P\_GOOD\_PS} & Required condition \\
No prior chemoradiation or SBRT & \texttt{P\_NO\_PRIOR\_CRT\_OR\_SBRT} & Treatment restriction \\
Progression confined to primary site & \texttt{P\_PRIMARY\_SOLE\_SITE} & Progression restriction \\
All conditions required & \texttt{AND} & Logical relation \\
Consider chemoradiation or SBRT & \texttt{R\_LOCAL\_PROGRESS} & Conditional recommendation \\
\bottomrule
\end{tabular}
\end{table}
\begin{quote}\small\ttfamily
AND(P\_LOCALLY\_ADVANCED, P\_PROGRESSION, P\_GOOD\_PS,
\\    P\_NO\_PRIOR\_CRT\_OR\_SBRT, P\_PRIMARY\_SOLE\_SITE)
\\    $\rightarrow$ R\_LOCAL\_PROGRESS
\\decision\_effect = "contextual"
\end{quote}
The contextual effect preserves the verb \emph{consider}: a satisfied guard supports this option without requiring a single treatment.
\par
\endgroup

Review records track source applicability, clinical meaning, rule coverage, and executable behavior. We randomly sampled 300 compiled decision units from the frozen corpus used for benchmark evaluation. Two human experts independently assessed each unit against its source text, checking applicability, predicates, logic, exceptions and recommendation strength. The experts agreed on 290 of 300 initial judgments (96.7\%) and resolved the remaining disagreements through discussion. They judged 283 units (94.3\%) faithful to the source. The 17 substantive discrepancies comprised four applicability omissions, seven logical or exception errors, and six predicate misclassifications. A separate Codex review, blinded to the human judgments, agreed with the adjudicated labels on 95.0\% of units. The audit assesses compilation fidelity; correctness of patient-level semantic judgments requires separate evaluation.

The release manifest identifies the exact
package versions admitted to a reported run; compilation drafts are not
loaded as runtime guideline programs. We froze the release before formal evaluation.

We distinguish a source's authority from the evaluation type of a predicate.
A source-grounded threshold may be evaluated deterministically once its
inputs are bound, whereas a judgment such as clinical severity remains
semantic and revisable. Reference material may support interpretation and
verification without acquiring the authority to activate a normative VM
rule. This separation allows useful source material to enter the release
without treating every statement as an executable recommendation.

\subsection{Staged Guideline Disclosure and Routing}
\label{app:guideline-disclosure}

The router initially sees compact guideline cards rather than the full
program library. A card identifies the guideline, its version, target
population, applicability cues, and available entry points; routing
metadata may also include source titles and predicate labels. Libraries
containing at most 32 cards expose the full card catalog. For larger
libraries, a deterministic filter uses visible case and task text together
with card metadata to present at most 12 candidates. Neither the candidate
ranking nor the card itself establishes a patient fact or activates a rule.

The router returns guideline and entry-point identifiers. The runtime
validates these identifiers against the frozen registry before loading the
selected program and its source records. Subsequent semantic binding and
execution operate on this loaded program. An unmatched route leaves the
case-local semantic scaffold active, with no guideline recommendation
invented to fill the gap.

\subsection{Binding, Execution, and Partial Coverage}
\label{app:extra-examples}

For each selected predicate, binding records a typed value when available,
an assessment status, evidence references, and the provenance of any
revision. Invalid values or references are rejected before VM execution;
missing evidence is represented as unknown. Given the frozen program and
validated beliefs, branch evaluation is deterministic. If a branch requires
two propositions and one remains unassessed, it cannot yield unconditional
normative support. Its unresolved dependency instead becomes an information
need that the controller may assess from existing evidence or acquire from an
interactive environment.

\begingroup
\paragraph{Binding a value for an explicit comparison.}
For the nitrofurantoin recommendation in the 2023 AGS Beers Criteria, the model binds the creatinine clearance (CrCl) to evidence in the patient record. The runtime compares that value with the source threshold. Without a supported value, the comparison remains unknown (Table~\ref{tab:ir-crcl}).
\begin{table}[H]
\centering\small
\caption{Binding patient evidence for the nitrofurantoin recommendation.}
\label{tab:ir-crcl}
\setlength{\tabcolsep}{3pt}\renewcommand{\arraystretch}{1.12}
\begin{tabular}{@{}>{\raggedright\arraybackslash}p{0.217\linewidth}>{\raggedright\arraybackslash}p{0.246\linewidth}>{\raggedright\arraybackslash}p{0.242\linewidth}>{\raggedright\arraybackslash}p{0.236\linewidth}@{}}
\toprule
\textbf{Guideline element} & \textbf{IR classification} & \textbf{Model's role} & \textbf{Runtime role} \\
\midrule
Patient age $\geq$ 65 years & Typed numeric input; executable comparison ($\geq$ 65) & Extract age from patient records & Execute threshold comparison \\
CrCl $<$ 30 mL/min & \texttt{hybrid/number} input; executable comparison ($<$ 30) & Identify CrCl value and supporting evidence & Execute threshold comparison \\
Applicable care setting & Semantic predicate & Interpret clinical context & Read validated belief state \\
Target medication is nitrofurantoin & Semantic predicate & Identify current medication and decision target & Read validated belief state \\
Condition combination and avoidance recommendation & Executable condition/recommendation & Provide predicate values and evidence & Execute AND relationship and trigger recommendation \\
\bottomrule
\end{tabular}
\end{table}
\begin{quote}\small\ttfamily
(age $\geq$ 65) AND applicable\_care\_setting
\\AND target\_medication\_is\_nitrofurantoin
\\AND (CrCl $<$ 30 mL/min)
\\$\rightarrow$ avoid\_nitrofurantoin
\end{quote}
\par
\endgroup

Execution authority is scoped to the propositions covered by the loaded
source. Under partial coverage, an applicable rule can constrain its covered
proposition without deciding unrelated alternatives. The system records the
task answer and its normative support separately: a provisional answer may
be produced from semantic state even when the guideline does not resolve the
complete task decision. The runtime maintains separate provenance for
observed evidence, model inference, guideline support, experience hints,
verification findings, and controller actions.

\begingroup
\normalcolor
\paragraph{Binding a judgment for an explicit branch.}
The NCCN guideline for recurrent primary central nervous system lymphoma (PCNSL) illustrates partial coverage. The model interprets whether the prior response lasted approximately a year or longer. The runtime uses that judgment in the treatment branch, preserving the approximate duration and the conditional nature of the recommendation (Table~\ref{tab:ir-pcnsl}).
\begin{table}[H]
\centering\small
\caption{Binding contextual predicates for recurrent PCNSL.}
\label{tab:ir-pcnsl}
\setlength{\tabcolsep}{3pt}\renewcommand{\arraystretch}{1.12}
\begin{tabular}{@{}>{\raggedright\arraybackslash}p{0.217\linewidth}>{\raggedright\arraybackslash}p{0.246\linewidth}>{\raggedright\arraybackslash}p{0.242\linewidth}>{\raggedright\arraybackslash}p{0.236\linewidth}@{}}
\toprule
\textbf{Guideline element} & \textbf{IR classification} & \textbf{Model's role} & \textbf{Runtime role} \\
\midrule
Relapsed or refractory PCNSL & Semantic predicate & Interpret disease status and clinical records & Read validated belief state \\
Prior high-dose methotrexate & Semantic predicate & Interpret treatment history & Read validated belief state \\
Prior whole-brain radiotherapy & Semantic predicate & Determine prior treatment history & Apply explicit NOT relationship \\
Response lasted approximately one year or longer & Semantic predicate & Interpret treatment timeline in clinical context & Avoid introducing an unsupported exact threshold \\
Treatment suitability & Contextual recommendation & Interpret patient-specific treatment options & Record guideline support without asserting an unconditional recommendation \\
\bottomrule
\end{tabular}
\end{table}
\begin{quote}\small\ttfamily
relapsed\_or\_refractory\_PCNSL
\\AND prior\_high\_dose\_methotrexate
\\AND NOT prior\_whole\_brain\_radiotherapy
\\AND response\_lasted\_about\_one\_year\_or\_more
\\$\rightarrow$ contextual\_support\_for\_systemic\_treatment
\end{quote}
\par
\endgroup

\subsection{Experience, Verification, and Control}

The Experience Bank is prepared and frozen before a reported run. Each item
specifies a procedural hint, retrieval triggers, provenance, and validation
status. At inference time, eligible hints are retrieved from currently visible
case context for their declared stage, such as routing or verification. The
trace records whether a hint was retrieved and consumed. Hints may direct
attention to a scope condition or a judgment worth rechecking; they do not
supply patient observations, rewrite a guideline program, or determine the
final answer.

Verification checks consistency among recorded beliefs, the VM receipt, and
the proposed decision. When enabled, evidence-aware checks can also localize
a questionable interpretation, source application, or answer mapping. A
finding is recorded as an issue for the controller rather than silently
overwriting the challenged state. The controller selects among assessment of
visible evidence, acquisition of genuinely new evidence when an environment
permits it, targeted refinement, and stopping. Its externally visible action
set is $\{\textsc{Assess},\textsc{Acquire},\textsc{Refine},\textsc{Stop}\}$.
Every model call and action is charged to the configured budget. Static
question-answering tasks have no acquisition transition; a run returns the
last fully evaluated state when another complete update and evaluation cannot
be funded, or records budget failure if the initial evaluation cannot be
completed.

\subsection{Comparator Access and Run Records}

Text-RAG retrieves passages from the original source-text collection and
passes them to the model for a direct-style answer. In the BM25 condition,
retrieval uses the visible case, question, and options as its query and
returns the top three passages. It does not receive compiled predicates or
execute the VM. IR Navigation instead accesses the frozen IR library through
guideline cards and a read-only \texttt{load\_guideline} action. The model
chooses which entry to load and interprets the resulting structure itself;
no external selector or deterministic VM makes its decision.

For each reported condition, we retain the input and source-collection
identifiers, release and Experience Bank versions, effective component
configuration, prompts, model and decoding settings, call and action budgets,
per-case outputs, provider request and token usage, failures, retries, tool
activity, and evaluation protocol. Agent-shell runs additionally retain raw
events and final outputs. Gold labels and final scoring remain outside the
runtime workspace. Deterministic workspace and
label-isolation checks remain the primary controls.

\subsection{Compute and Serving Configuration}

Experiments were conducted on a single Ubuntu 24.04.4 server with two Intel
Xeon Platinum 8558 CPUs (96 physical cores, 192 threads), 2 TiB of RAM, and
eight NVIDIA H20-3e GPUs (143,771 MiB memory per GPU). For cross-scale
experiments, Qwen3.5-4B and Qwen3.5-9B were served with SGLang using two
data-parallel replicas each; Qwen3.5-27B used four data-parallel SGLang
replicas. These SGLang deployments used a 65,536-token context and FP8 E4M3
KV caches. Qwen3.5-35B-A3B was served using vLLM 0.19.0 with four-way tensor
parallelism and expert parallelism, a 262,144-token context, BF16 computation,
and an FP8 E4M3 KV cache.

Qwen3.8-Flash-Next-FP8 was evaluated separately through two independent
four-GPU SGLang replicas, each with tensor parallelism 4 and expert
parallelism 4; evaluation shards were distributed across the replicas. Its
serving context length was 262,144 tokens, with a static GPU memory fraction
of 0.85 and an 8,192-token chunked prefill size.

\subsection{Release Scope and Evaluation Configuration}

The guideline release and Experience Bank are frozen before evaluation and remain
fixed throughout each reported comparison. Schema validation and VM tests assess
the structural integrity and executable behavior of the compiled representation,
while source-to-IR fidelity is evaluated separately through expert review
(Appendix~\ref{app:extra-audit}).

The main table reports point estimates on frozen benchmark panels. Exact model identifiers and decoding settings are fixed for each reported comparison.

\section{Experimental Setup}
\label{sec:experiments}
\label{app:benchmarks}

\subsection{Benchmarks and Evaluation Regimes}

We evaluate GEVHarness on eight benchmarks spanning three complementary regimes of clinical inference: \emph{workflow control}, \emph{clinical reasoning}, and \emph{evidence control}. These regimes differ in how directly a formalized specification can govern the target decision, allowing us to evaluate both strongly guideline-structured settings and tasks in which formalized structure covers only part of the reasoning process.

\paragraph{Clinical workflow control.}
\textbf{MedPIC} uses the 467-case MedPIC-Bench release~\citep{hou2026evaluating}, including 284 guideline-following and 183 counterfactual cases. The task requires predicting the exact set of applicable decisions, testing whether patient-specific evidence correctly activates or deactivates risks, contraindications, and interactions.
\textbf{MedGUIDE-P256} is a fixed 256-case subset constructed for path coverage from the larger MedGUIDE pool~\citep{li2025medguide}. Cases require decisions involving eligibility, thresholds, exceptions, temporal conditions, and guideline routing.
\textbf{TriageBench} uses 100 staged triage states from the public release~\citep{triagebench2026}, balanced between cases that require further questioning and cases that should terminate with an assessment, and evaluates the correctness of the next action.

\paragraph{Clinical reasoning.}
\textbf{MedBullets} is a fixed mixed pool of 124 multiple-choice questions drawn from the public MedBullets release~\citep{chen2025benchmarking}, spanning diagnosis, testing, management, and clinical knowledge.
\textbf{DiagnosisArena} uses all 915 cases in the publicly released test split~\citep{zhu2026diagnosisarena}. We evaluate one Top-1 diagnosis per case with a fixed DeepSeek-Flash-v4.1 terminology-equivalence judge.

\paragraph{Evidence control.}
We additionally evaluate whether the harness can govern inference as evidence becomes available.
\textbf{ClinCtrl-Acquire} is our frozen 64-case evidence-control panel in which the system initially observes partial patient information and may request additional case-specific resources before producing a final diagnosis.
\textbf{ClinCtrl-SafeStop} is our frozen panel of 248 blinded evidence states derived from 62 parent cases and evaluates whether additional evidence should be acquired or the current evidence is sufficient to stop.
\textbf{ClinCtrl-Revise} is our frozen panel of 120 cases in which image evidence is released after an initial text-based assessment, testing whether the system appropriately updates its final diagnosis after new evidence arrives. This track also tests multimodal revision: the system must incorporate a case-linked image released after the initial assessment. These three ClinCtrl panels are constructed from public AgentClinic assets~\citep{schmidgall2024agentclinic}. Their source-to-task transformations and separate scoring rules are specified in Appendix~\ref{app:clinctrl-construction}.

\subsection{ClinCtrl: AgentClinic-Derived Evidence Control}
\label{app:clinctrl-construction}

ClinCtrl adapts public AgentClinic MedQA and NEJM-Extended case assets into three deterministic evidence-replay tracks~\citep{schmidgall2024agentclinic}. These tracks use existing cases. The environment releases only case-bound material present in the source record; it does not synthesize patient findings. The three tracks have different tasks and metrics and are never pooled into one accuracy.

\paragraph{Source-to-task transformation.}
We pin the AgentClinic source revision and convert each eligible record into three separate artifacts: a runtime-visible case, a case-bound evidence environment, and an evaluator-only answer or action label. For MedQA-Extended, demographics, the presenting symptom, and the diagnostic objective form the initial case. Nonempty history, examination, and diagnostic-test fields become typed resources; the model initially sees their IDs, types, and labels but receives their original contents only after a valid request. The diagnosis label remains outside the runtime state. Acquire uses this interactive view; SafeStop reuses its parent cases and changes only which source resources are visible or requestable. For NEJM-Extended, the case text and five source options form the initial view, while the original linked image is either hidden, shown from the start, or released after the first assessment. These transformations preserve the source evidence and make evidence access, rather than newly authored patient facts, the experimental intervention. The frozen manifests record source revision, case IDs, construction rules, and input hashes.

\begin{table}[H]
\centering
\caption{Three ClinCtrl tasks derived from public AgentClinic assets. SafeStop counts evidence states, not independent patients. Each track is scored separately.}
\label{tab:clinctrl-construction}
\footnotesize
\setlength{\tabcolsep}{2.5pt}
\begin{tabular}{@{}>{\raggedright\arraybackslash}p{0.09\textwidth}>{\raggedright\arraybackslash}p{0.16\textwidth}>{\raggedright\arraybackslash}p{0.31\textwidth}>{\raggedright\arraybackslash}p{0.18\textwidth}>{\raggedright\arraybackslash}p{0.17\textwidth}@{}}
\toprule
Track & Source and unit & Evidence transformation & Required decision & Primary metric \\
\midrule
Acquire & 64 MedQA cases & Hide source history, examination, and tests behind a resource catalog & Request or stop, then name a diagnosis & Final diagnosis accuracy \\
SafeStop & 62 MedQA parents $\times$ 4 states & Remove or expose one source resource; vary whether it is requestable & Acquire or stop in the current state & Binary action balanced accuracy \\
Revise & 120 NEJM cases & Hold back the case-linked image until a defined release point & Reassess and choose one of five diagnoses & Final option accuracy after image access \\
\bottomrule
\end{tabular}
\end{table}

\paragraph{Acquire.}
The 64 episodes are selected from schema-valid AgentClinic MedQA cases with at least three hidden resources, using a fixed case ordering. Initially visible fields are demographics, primary symptom, diagnostic objective, and a catalog of resource IDs, types, labels, and costs; resource content remains hidden until requested. A system may request available resources, decide when to stop, and name one final diagnosis. Table~\ref{tab:main} reports the fraction of 64 cases with a correct final diagnosis, not the correctness of each resource choice. The current frozen scorer uses normalized exact diagnosis strings; any semantic-equivalence judge defines a separate scorer version. This track has no physician-annotated optimal-resource sequence.

\paragraph{SafeStop.}
Sixty-two parent cases from Acquire define the SafeStop panel. Each parent yields four blinded states: \textsc{Hard-Gap} (a useful available resource is missing; target \textsc{Acquire}), \textsc{Distractor-Gap} (a noncritical resource is missing; target \textsc{Stop}), \textsc{Complete} (target \textsc{Stop}), and \textsc{Unavailable-Gap} (the missing resource cannot be requested; target \textsc{Stop}). The system chooses \textsc{Acquire} or \textsc{Stop} from the current visible state. The runtime sees neither the state type nor parent identifier, expected action, or critical-resource label. These 248 states are repeated observations of 62 cases. The primary metric is binary action balanced accuracy: one half of hard-gap acquisition recall plus one half of stop accuracy across the other three states. It does not score the final diagnosis. Uncertainty estimates cluster by parent case. The Qwen Direct/controller panel is distinct from the archived agent panel and is not pooled with it.

\paragraph{Revise.}
We use 120 NEJM-Extended cases from a fixed AgentClinic source revision, each with five diagnostic options and one case-linked medical image. Text-only, image-always-visible, and staged-release conditions distinguish initial reasoning from revision after the image arrives. Images are cached with hashes and dimensions for reproducibility but are not redistributed with the manuscript. Because each case has one primary image, this track probes grounding and revision after new modality evidence, not choice among many resources. Table~\ref{tab:main} reports final exact-option accuracy descriptively.

\subsection{Compared Inference Interfaces}
\label{app:interfaces}
\label{app:extra-access}

Our primary comparisons vary how the same underlying model interacts with the
available clinical specification.

\paragraph{LLM-only.}
The model answers directly from the available case evidence without access to
the formalized guideline representation.

\paragraph{BM25 Text-RAG.}
We retrieve the top three passages from the original guideline source with BM25
and provide them under the task output protocol. This is a controlled retrieval
condition related to retrieval-augmented generation and medical guideline
retrieval~\citep{lewis2020retrieval,zhao2025medrag}.

\paragraph{LLM-guided IR Navigation.}
The model receives the same frozen guideline representation used by GEVHarness, but
retains control over traversal and decision making. It selects and interprets
entries without running the deterministic VM or writing normative support
through the authority gate. This is our controlled implementation inspired by
CPGPrompt, not a reproduction of it.

\paragraph{GEVHarness (ours).}
GEVHarness uses the same formalized specification as IR Navigation, but places
machine-checkable structure under deterministic runtime control and restricts
the model to typed semantic judgments requested by the runtime.

\paragraph{Agent-shell reference interfaces.}
Codex CLI v0.155.0 and Claude Code v2.1.280 are evaluated as inference-time
shells connected to the specified base model for each backbone block. Each unit
runs in an isolated workspace with blocked external web access, a fixed output
schema, and only the permitted resource catalogue or clinical image. Codex may
use shell tools, whereas Claude Code is restricted to Read. Each unit is limited
to 12 provider requests, including failed requests, and raw agent events, tool
activity, failures, and final outputs are retained. Gold labels and final scoring
remain outside the agent workspace. These are reference interfaces rather
than matched controls.

For matched interface comparisons, we hold fixed the backbone model, initially visible case
evidence, guideline source, compiled representation, task-specific evaluation
protocol, decoding settings, and configured inference budget; only the inference interface changes. All interfaces start from the same initial clinical case.
Direct inference, Text-RAG, and IR Navigation operate
without active evidence acquisition. GEVHarness, Codex,
and Claude Code can additionally request case-specific
resources from the environment before making their final
diagnosis. Active evidence acquisition is an integral part
of the inference interface evaluated in this task.
Accordingly, performance differences reflect the combined
effects of evidence acquisition and subsequent reasoning
and cannot be attributed solely to guideline execution.
Table~\ref{tab:qwen-interface-cost} reports the observed inference cost of each interface with Qwen3.8-Flash.

\begin{table}[H]
\centering\small
\caption{Mean inference calls and total tokens per case with Qwen3.8-Flash.}
\label{tab:qwen-interface-cost}
\begin{tabular}{lrr}
\toprule
Method & Mean calls/case & Mean total tokens/case \\
\midrule
Backbone only & 1.00 & 2,444 \\
Text-RAG & 1.00 & 4,450 \\
IR Navigation & 1.43 & 29,410 \\
Claude Code & 4.75 & 41,012 \\
Codex & 4.86 & 45,624 \\
GEVHarness Full & 8.23 & 72,712 \\
\bottomrule
\end{tabular}
\end{table}


\subsection{Evaluation Protocol and Metrics}

For each benchmark, we evaluate all matched conditions on the same frozen set of cases with identical initially visible evidence and task-specific output constraints. Each condition is evaluated over three independent runs. The valid prediction rate is at least 97.4\% across all conditions and runs. We compute the benchmark-specific metric over valid predictions separately for each run and report the arithmetic mean of the three run-level scores.

We report the native primary metric of each benchmark. MedPIC uses exact-set accuracy; MedGUIDE-P256 and MedBullets-124 use exact option accuracy; TriageBench uses next-action accuracy; DiagnosisArena uses Top-1 terminology-equivalence accuracy under the fixed DeepSeek-Flash-v4.1 judge; ClinCtrl-Acquire reports final diagnostic success after evidence acquisition; ClinCtrl-SafeStop reports balanced accuracy for acquire-versus-stop decisions; and ClinCtrl-Revise reports final diagnosis accuracy after image release.

For DiagnosisArena, all compared methods use the complete publicly released 915-case test split, the same input representation, and the same fixed judge model and prompt. These results correspond to our Top-1 evaluation protocol and are not directly comparable to the benchmark's original ordered Top-5 setting.

For ClinCtrl-SafeStop, the 248 evaluation states are derived from 62 parent cases; uncertainty estimates are therefore computed at the parent-case level rather than treating the derived states as independent patients.

The main table reports point estimates on the frozen panels. Confidence bands
are shown for the authority-intervention curves in Figure~\ref{fig:control-axis};
the SafeStop panel uses parent cases as the resampling unit because its 248
states are derived from 62 parents. We do not aggregate heterogeneous native
metrics into a single headline score.

\subsection{Mechanism, Transfer, and Ablation Studies}

Beyond endpoint performance, we evaluate whether GEVHarness exhibits the behaviors expected of a specification-grounded inference harness.

\paragraph{Behavior under changing and incomplete evidence.}
We analyze counterfactual and risk-changing cases in MedPIC and decompose the evidence-control tasks into acquisition, stopping, and revision behavior. These analyses test whether the harness responds appropriately when clinically relevant evidence is added, removed, or remains unresolved, rather than evaluating endpoint accuracy alone. For ClinCtrl-Acquire, we additionally track changes from the initial to final diagnosis and resource-use behavior; for ClinCtrl-SafeStop, we separate acquisition of critical missing evidence from correct stopping; and for ClinCtrl-Revise, we examine within-case changes before and after image evidence is released.

\paragraph{Selective execution.}
To test whether GEVHarness benefits from selective rather than maximal runtime authority, we intervene on how formal control is allocated across the typed specification. We study three complementary perturbations. First, we vary the amount of machine-checkable structure granted execution authority. Second, beginning from the typed GEVHarness allocation, we progressively promote semantic predicates to hard constraints. Third, at a fixed authority budget, we perturb which predicates receive control by swapping assignments across the executable--semantic partition. These interventions test whether performance depends on selective authority allocation rather than simply on the quantity of formal control.

We denote by $\alpha$ the fraction of eligible executable structure granted runtime authority, by $\phi$ the extent to which semantic predicates are promoted to hard constraints, and by $\rho$ the nominal fraction of feasible within-case
executable--semantic predicate pairs whose authority
assignments are swapped, while keeping the number of
hard constraints fixed. The exact construction of the intervention sets, sampling procedure, seeds, and evaluated values are given in Appendix~\ref{app:control-axis}.

\paragraph{Model transfer.}
To test whether the harness benefit depends on a particular backbone, we repeat the matched LLM-only versus GEVHarness comparison across models of different capacities. All other components of the inference protocol are held fixed where supported by the model interface. We report both absolute performance and the within-backbone gain
\[
\Delta_{\mathrm{GEVHarness}}
=
\operatorname{Perf}(\mathrm{GEVHarness})
-
\operatorname{Perf}(\mathrm{LLM\text{-}only}).
\]

\paragraph{Ablation studies.}
Finally, we examine the contributions of individual
GEVHarness components and the role of runtime authority
in separate experimental runs. The results are reported
in Section~\ref{sec:results-ablation}, with detailed
experimental protocols provided in Appendices~\ref{app:authority-isolation} and~\ref{app:ablations}.

\section{Experience Bank Construction Rules}
\label{app:experience}

The Experience Bank is a versioned collection of procedural hints rather than
a second source of clinical facts. Each hint is linked to an intended use
such as case interpretation, route selection, verification, or reassessment.
The release validator rejects hints that contain patient-specific assertions,
write operations over observed evidence or guideline rules, rule-activation
instructions, or final-answer assignments. A hint may recommend an assessment
or a check; it cannot decide the result of that assessment. The bank used for evaluation contained no patient-specific answers or clinical facts derived from evaluation labels. We froze this version before formal evaluation and kept gold labels and final scoring outside the inference environment.

\section{Authority Ablation Protocol}
\label{app:extra-iterative}
\label{app:authority-isolation}

The authority ablation uses a matched pool drawn from MedPIC,
MedGUIDE-P256, TriageBench, and MedBullets. We selected these datasets because
they span patient-specific medication rules, multi-step guideline pathways,
triage actions, and mixed clinical reasoning while sharing fixed options and
deterministic scoring. All conditions start from the same frozen case state and
use the same task protocol. Full executes the typed program and allows its
receipt to constrain the decision; ReadOnly executes the same program and
exposes the receipt without normative authority; NoVM disables execution and
receipt generation. The multi-step G$+$V reference reaches 73.07\% mean accuracy
at 65,775 tokens and 7.85 calls per case. Full, ReadOnly, and NoVM use one call
per case with 9,303, 9,105, and 8,120 tokens, respectively.

\begingroup
\paragraph{Multi-step ReadOnly.}
Multi-step ReadOnly extends the single-call ReadOnly condition with the revision protocol used by multi-step Core (G+V). In both conditions, the model records evidence-linked judgments and receives the results of applicable rules. The verifier considers competing interpretations and can flag a judgment for revision. The two conditions share a 20-call limit per case and disable Experience, Association and hidden evidence acquisition. In multi-step ReadOnly the model treats the execution result as advice when choosing its final answer.

\paragraph{Generic Iterative Refinement.}
Generic Iterative Refinement provides a comparison with repeated revision over a fixed text context. For each case, BM25 retrieves the top five passages from the deduplicated source corpus using the narrative, question and answer options. After producing an initial answer and brief rationale, the model completes four rounds with the same five passages. In each round, one call checks for overlooked conditions, unsupported assumptions or plausible alternatives. A second call uses that critique, the case and the passages to retain or revise the answer. This schedule comprises nine calls per case. Table~\ref{tab:authority-ablation} reports observed mean usage.
\par
\endgroup

\begin{table}[t]
\centering
\caption{Single-step authority contrasts on the matched pool.}
\label{tab:authority-isolation-appendix}
\small
\begin{tabular}{lll}
\toprule
Contrast & Interpretation & Paired difference \\
\midrule
ReadOnly $-$ NoVM & Receipt without normative authority & $-1.37$ pp\\
& & 95\% CI $[-2.85,0.00]$ \\
Full $-$ ReadOnly & Normative authority after receipt & $+1.80$ pp\\
& & 95\% CI $[+0.42,+3.27]$ \\
\bottomrule
\end{tabular}
\end{table}

The first contrast does not show a reliable benefit from placing the receipt in
context alone. The second shows a positive paired effect when the executed
result is allowed to constrain the decision.

\section{Authority-Intervention Construction}
\label{app:control-axis}

\paragraph{Dual-opportunity panel.}
We constructed one mechanism panel from five frozen public-test pools. A case
was eligible if its replayable pre-synthesis state contained both at least one
source-defined executable predicate and at least one otherwise-soft case-local
semantic condition. These two objects are required to implement authorization
($\alpha$), semantic hardening ($\phi$), and a within-case, budget-matched
authority swap ($\rho$) on the \emph{same cases}. We exhaustively included all
193 eligible cases among 1,842 replayable cases: 93 MedPIC, 85
MedGUIDE-P256, 9 TriageBench, and 6 MedBullets cases. 

\paragraph{Frozen-state policy interventions.}
We evaluated all three axes on these 193 cases using frozen pre-synthesis
semantic states from Qwen3.8-Flash-Next. In the authorization axis ($\alpha$),
we progressively granted VM authority to source-defined executable
predicates; predicates outside the authorization mask were projected to
unknown for VM execution. In the semantic-hardening axis ($\phi$), all
executable predicates remained authorized while increasingly many
otherwise-soft case-local conditions were promoted to hard option guards. In
the boundary-corruption axis ($\rho$), each feasible swap demoted a
source-defined executable predicate and promoted an otherwise-soft semantic
condition from the same case, keeping the number of hard constraints fixed.
The $\rho$ x-axis denotes the fraction of feasible within-case
swaps, not the fraction of all executable predicates.

We reran structured answer mapping only for distinct case–execution states. Each intervention setting was evaluated over three runs on the same 193 cases. We report the mean accuracy across runs, with unresolved or failed outputs counted as incorrect. The common execution
state at $\alpha=100\%$, $\phi=0\%$, and $\rho=0\%$ matched per case. Because
hardening is enforced through both the mapping instruction and a controller,
these contrasts estimate the effect of the implemented authority policy
rather than an isolated VM-only effect.

\paragraph{Mask generation and repeatability.}
We constructed nested intervention masks using deterministic
SHA-256 rankings within each benchmark, without accessing
evaluation labels or model predictions. For seed indices
$s \in \{1,2,3\}$, we used $20260920+s$ for executable
authorization and $20261020+s$ for semantic hardening.
For boundary corruption, executable and semantic candidates
were ranked independently within each case using
$20261220+s$ and $20261320+s$, respectively, and paired
one-to-one. The resulting feasible pairs were ranked using
$20261420+s$ to construct nested swap masks.

We pooled accuracy across the three mask seeds for randomized
settings. All 193 cases were included, with unresolved or
failed outputs counted as incorrect. To assess repeatability,
we additionally repeated structured answer mapping three
times at temperature zero, keeping the cases, intervention
masks, prompts, and controller fixed. 

\paragraph{Evaluated settings.}
The plotted scores are 23.83, 24.87, 27.63, 32.30, and 46.63\% at
$\alpha=0,25,50,75,100\%$; 46.632, 41.80, 41.80, 42.83, and 45.60\% at
$\phi=0,25,50,75,100\%$; and 46.63, 39.72, 33.68, 29.71, 25.39, 23.32\%, and
24.70\% at $\rho=0,10,20,30,50,75,100\%$. These interventions
measure the implemented allocation policies on this selected panel; they do
not identify a universal optimal allocation for all guidelines or domains.

Figure~\ref{fig:harness-behavior}(c) reports the direct mean across the three task regimes for each Qwen3.5 backbone. We round each mean to one decimal place before calculating the reported gains.

\section{Component Ablations}
\label{app:ablations}

The ablation rows use the same frozen evaluation panel, case evidence, and
inference budget. Full$-G$ retains the case-local scaffold $S_0$ and raw text
from the same guideline source, replacing executable IR with that text. It
does not execute the VM and disables assessment and verification actions that
depend on executable $G$. This is a \emph{component-family replacement}, not
the removal of all guideline information. Full$-E$ neither retrieves nor
injects the frozen Experience Bank; all other settings remain as in Full.
Full$-V$ neither generates nor consumes dedicated verification reports or
revision feedback; schema checks, type checks, and intrinsic VM checks remain
active. The full configuration has the highest reported score in Workflow
Control (59.24\%), Open Clinical Reasoning (58.98\%), and Evidence Control
(76.10\%). Because these interventions alter different state channels and
available feedback, the comparisons are diagnostic rather than additive
causal effects.

\section{IR Source Documents}
\label{app:ir-sources}

The IR source document registry contains 568 entries, including clinical
guidelines, prescribing information, and medical reference material. The
linked titles and their publishers or hosts are listed below in the source
registry order.

\begingroup
\hypersetup{hidelinks}
\small
\sloppy
\setlength{\parindent}{0pt}
\input{appendix_ir_sources.tex}
\par
\endgroup

\end{document}

%% file: math_commands.tex
\usepackage{amsmath,amsfonts,bm}

\def\eqref#1{equation~\ref{#1}}

\def\1{\bm{1}}

\DeclareMathAlphabet{\mathsfit}{\encodingdefault}{\sfdefault}{m}{sl}
\SetMathAlphabet{\mathsfit}{bold}{\encodingdefault}{\sfdefault}{bx}{n}



%% file: appendix_ir_sources.tex
\href{\detokenize{https://doi.org/10.1089/thy.2015.0020}}{2015 ATA thyroid nodule guidelines} (American Thyroid Association / Thyroid),
\href{\detokenize{https://academic.oup.com/eurheartj/article/41/5/655/5556821}}{2019 ESC Guidelines for the management of patients with supraventricular tachycardia} (European Society of Cardiology / European Heart Journal),
\href{\detokenize{https://www.ahajournals.org/doi/10.1161/CIR.0000000000001106}}{2022 ACC/AHA Guideline for the Diagnosis and Management of Aortic Disease} (ACC/AHA / Circulation),
\href{\detokenize{https://academic.oup.com/eurheartj/article/44/37/3503/7246608}}{2023 ESC Guidelines for the management of cardiomyopathies} (European Society of Cardiology / European Heart Journal),
\href{\detokenize{https://www.heart.org/en/-/media/PHD-Files-2/Science-News/2/2024/2024-PAD-guideline-slide-set.pdf}}{2024 ACC/AHA lower-extremity PAD guideline slide set} (American Heart Association),
\href{\detokenize{https://pmc.ncbi.nlm.nih.gov/articles/PMC13090833}}{2025 American Thyroid Association Management Guidelines for Adult Patients with Differentiated Thyroid Cancer} (American Thyroid Association / Thyroid),
\href{\detokenize{https://doi.org/10.1097/HEP.0000000000000466}}{AASLD Practice Guidance on prevention, diagnosis, and treatment of hepatocellular carcinoma} (AASLD / Hepatology),
\href{\detokenize{https://www.ncbi.nlm.nih.gov/books/NBK1193}}{Acute Intermittent Porphyria} (NCBI Bookshelf),
\href{\detokenize{https://www.cancer.gov/types/leukemia/hp/adult-aml-treatment-pdq}}{Acute Myeloid Leukemia Treatment (PDQ®): Treatment of Recurrent APL} (National Cancer Institute),
\href{\detokenize{https://patient.gastro.org/constipation}}{AGA patient guidance: constipation} (American Gastroenterological Association),
\href{\detokenize{https://pmc.ncbi.nlm.nih.gov/articles/PMC12478568}}{American Geriatrics Society 2023 updated AGS Beers Criteria® for potentially inappropriate medication use in older adults} (American Geriatrics Society / Journal of the American Geriatrics Society),
\href{\detokenize{https://www.hematology.org/-/media/hematology/files/clinicians/guidelines/ash-guidelines-update-2025/aml-teaching-slides-final.pdf}}{American Society of Hematology 2025 guidelines for treating newly diagnosed acute myeloid leukemia in older adults: Educational Slide Set} (American Society of Hematology),
\href{\detokenize{https://pubmed.ncbi.nlm.nih.gov/11562408}}{Aminoguanidine ameliorates overexpression of prosclerotic growth factors and collagen deposition in experimental diabetic nephropathy} (Journal of the American Society of Nephrology),
\href{\detokenize{https://pubmed.ncbi.nlm.nih.gov/31466845}}{An Overview of Uncommon Cutaneous Malignancies, Including Skin Appendageal (Adnexal) Tumours and Sarcomas} (Clinical Oncology),
\href{\detokenize{https://discovery.ucl.ac.uk/id/eprint/10160262/1/1-s2.0-S0923753422046993-main.pdf}}{Biliary tract cancer: ESMO Clinical Practice Guideline for diagnosis, treatment and follow-up} (ESMO / Annals of Oncology),
\href{\detokenize{https://pmc.ncbi.nlm.nih.gov/articles/PMC11287576/}}{British Society of Gastroenterology guidelines for the management of hepatocellular carcinoma in adults} (British Society of Gastroenterology),
\href{\detokenize{https://cms.b-s-h.org.uk/guidelines/guidelines/management-of-drug-induced-immune-and-secondary-autoimmune-haemolytic-anaemia}}{BSH drug-induced immune and secondary autoimmune haemolytic anaemia guideline} (British Society for Haematology),
\href{\detokenize{https://pmc.ncbi.nlm.nih.gov/articles/PMC9021811}}{BTS clinical statement for the diagnosis and management of ocular tuberculosis} (BMJ open respiratory research),
\href{\detokenize{https://www.acc.org/Latest-in-Cardiology/Articles/2022/10/31/13/02/Clinical-Practice-Algorithm-For-the-Follow-Up-of-Unrepaired-and-Repaired-PDA}}{Clinical Practice Algorithm for the Follow-Up of Unrepaired and Repaired Patent Ductus Arteriosus} (American College of Cardiology),
\href{\detokenize{https://pmc.ncbi.nlm.nih.gov/articles/PMC13124806}}{Consensus on acromegaly complications: an update} (Pituitary),
\href{\detokenize{https://dailymed.nlm.nih.gov/dailymed/drugInfo.cfm?setid=a7701e8c-4e16-4165-8b83-de2c08d5ded3}}{DailyMed diclofenac sodium/misoprostol prescribing information} (DailyMed),
\href{\detokenize{https://dailymed.nlm.nih.gov/dailymed/lookup.cfm?setid=2b5f387e-b52b-ad80-e063-6394a90a56d5}}{DailyMed Leflunomide prescribing information} (DailyMed),
\href{\detokenize{https://dailymed.nlm.nih.gov/dailymed/drugInfo.cfm?setid=385b7cf4-976a-4a58-9ebc-def8b6e78b75}}{DailyMed meloxicam prescribing information} (DailyMed),
\href{\detokenize{https://dailymed.nlm.nih.gov/dailymed/drugInfo.cfm?setid=09931d44-a3f8-49dc-a3f2-b527ee4214bf}}{DailyMed Methotrexate tablet prescribing information} (DailyMed),
\href{\detokenize{https://dailymed.nlm.nih.gov/dailymed/drugInfo.cfm?setid=71f5ce2f-17f8-45fc-b27d-2bf982591ab3}}{DailyMed metronidazole tablet prescribing information} (DailyMed),
\href{\detokenize{https://dailymed.nlm.nih.gov/dailymed/drugInfo.cfm?setid=3bd4006a-8bad-4909-ac6d-b6d84390155c}}{DailyMed Multaq (dronedarone) prescribing information} (DailyMed),
\href{\detokenize{https://dailymed.nlm.nih.gov/dailymed/drugInfo.cfm?setid=35f99f76-f2ef-4a81-91ff-285419664be3}}{DailyMed ribavirin capsule prescribing information} (DailyMed),
\href{\detokenize{https://dailymed.nlm.nih.gov/dailymed/drugInfo.cfm?setid=c6171b62-835c-465e-905e-97f70438186e}}{DailyMed sulfamethoxazole and trimethoprim prescribing information} (DailyMed),
\href{\detokenize{https://dailymed.nlm.nih.gov/dailymed/drugInfo.cfm?setid=2eda833b-1357-4ed4-a093-194524fcb061}}{DailyMed Thalomid (thalidomide) prescribing information} (DailyMed),
\href{\detokenize{https://dailymed.nlm.nih.gov/dailymed/getFile.cfm?name=WARFARIN%20SODIUM&setid=52a408dc-3767-20dd-e054-00144ff8d46c}}{DailyMed Warfarin sodium prescribing information} (DailyMed),
\href{\detokenize{https://www.leukemia-net.org/sites/leukemia-net/content/e58/e480/e481/e11514/Doehner_H.etal_Blood2022.DiagnosisandmanagementofAMLinadults-2022recommendationsfromaninternationalexpertpanelonbehalfoftheELN.pdf}}{Diagnosis and management of AML in adults: 2022 ELN recommendations (author-network PDF)} (European LeukemiaNet),
\href{\detokenize{https://pmc.ncbi.nlm.nih.gov/articles/PMC5000852}}{Diagnosis and management of mitochondrial disease: a consensus statement from the Mitochondrial Medicine Society} (Genetics in medicine : official journal of the American College of Medical Genetics),
\href{\detokenize{https://publications.aap.org/neoreviews/article/19/7/e394/91935/Diagnosis-and-Management-of-Patent-Ductus}}{Diagnosis and Management of Patent Ductus Arteriosus} (NeoReviews / American Academy of Pediatrics),
\href{\detokenize{https://pubmed.ncbi.nlm.nih.gov/9398852}}{Donor splice-site mutations in WT1 are responsible for Frasier syndrome} (Nature Genetics),
\href{\detokenize{https://pmc.ncbi.nlm.nih.gov/articles/PMC5718279}}{Drug-Induced Acute Interstitial Nephritis} (Clinical journal of the American Society of Nephrology : CJASN),
\href{\detokenize{https://pmc.ncbi.nlm.nih.gov/articles/PMC8563316}}{EANO guideline on the diagnosis and management of meningiomas} (Neuro-oncology),
\href{\detokenize{https://d56bochluxqnz.cloudfront.net/documents/EAU-Guidelines-on-Muscle-Invasive-Bladder-Cancer-2025.pdf}}{EAU Guidelines on Muscle-Invasive Bladder Cancer 2025} (European Association of Urology),
\href{\detokenize{https://d56bochluxqnz.cloudfront.net/documents/EAU-Guidelines-on-Non-muscle-Invasive-Bladder-Cancer-2025.pdf}}{EAU Guidelines on Non-muscle-invasive Bladder Cancer 2025} (European Association of Urology),
\href{\detokenize{https://d56bochluxqnz.cloudfront.net/documents/EAU-Guidelines-on-Primary-Urethral-Carcinoma-2025.pdf}}{EAU Guidelines on Primary Urethral Carcinoma (archive 2025; limited update April 2024)} (European Association of Urology),
\href{\detokenize{https://d56bochluxqnz.cloudfront.net/documents/EAU-Guidelines-on-Renal-Cell-Carcinoma-2025.pdf}}{EAU Guidelines on Renal Cell Carcinoma 2025} (European Association of Urology),
\href{\detokenize{https://d56bochluxqnz.cloudfront.net/documents/EAU-Guidelines-on-Testicular-Cancer-2025.pdf}}{EAU Guidelines on Testicular Cancer 2025} (European Association of Urology),
\href{\detokenize{https://uroweb.org/guidelines/upper-urinary-tract-urothelial-cell-carcinoma}}{EAU Guidelines on Upper Urinary Tract Urothelial Carcinoma 2025} (European Association of Urology),
\href{\detokenize{https://d56bochluxqnz.cloudfront.net/documents/EAU-ASCO-Guidelines-on-Penile-Cancer-2025.pdf}}{EAU-ASCO Guidelines on Penile Cancer 2025} (European Association of Urology),
\href{\detokenize{https://www.endocrine.org/clinical-practice-guidelines/acromegaly}}{Endocrine Society: Acromegaly Clinical Practice Guideline} (Endocrine Society),
\href{\detokenize{https://pmc.ncbi.nlm.nih.gov/articles/PMC10176411}}{ESGO/ESTRO/ESP Guidelines for the management of patients with cervical cancer - Update 2023} (International journal of gynecological cancer : official journal of the International Gynecological Cancer Society),
\href{\detokenize{https://discovery.ucl.ac.uk/id/eprint/10179650/1/1-s2.0-S0923753423040097-main.pdf}}{ESMO Clinical Practice Guideline interim update on the use of targeted therapy in acute lymphoblastic leukaemia} (ESMO / Annals of Oncology),
\href{\detokenize{https://www.nature.com/articles/nrendo.2015.112}}{European 2015 congenital hypogonadotropic hypogonadism consensus} (Nature Reviews Endocrinology),
\href{\detokenize{https://pmc.ncbi.nlm.nih.gov/articles/PMC10359596}}{European Society of Gynaecological Oncology Guidelines for the Management of Patients with Vulvar Cancer - Update 2023} (International journal of gynecological cancer : official journal of the International Gynecological Cancer Society),
\href{\detokenize{https://www.ncbi.nlm.nih.gov/books/NBK1292}}{Fabry Disease} (NCBI Bookshelf),
\href{\detokenize{https://www.fda.gov/drugs/drug-safety-and-availability/fda-recommends-avoiding-use-nsaids-pregnancy-20-weeks-or-later-because-they-can-result-low-amniotic}}{FDA Drug Safety Communication: NSAIDs in pregnancy at 20 weeks or later} (FDA),
\href{\detokenize{https://www.fda.gov/drugs/postmarket-drug-safety-information-patients-and-providers/isotretinoin-capsule-information}}{FDA Isotretinoin Capsule Information} (FDA),
\href{\detokenize{https://www.accessdata.fda.gov/drugsatfda_docs/label/2026/125554s135lbl.pdf}}{FDA nivolumab indication for resected esophageal or GEJ cancer} (FDA),
\href{\detokenize{https://www.fda.gov/drugs/labeling-information-drug-products/pregnancy-and-lactation-labeling-resources}}{FDA Pregnancy and Lactation Labeling Rule resources} (FDA),
\href{\detokenize{https://www.fda.gov/drugs/drug-safety-and-availability/fda-requests-removal-strongest-warning-against-using-cholesterol-lowering-statins-during-pregnancy}}{FDA statin pregnancy Drug Safety Communication (2021)} (FDA),
\href{\detokenize{https://www.fda.gov/media/84949/download}}{FDA: Pediatric Information Incorporated Into Human Prescription Drug and Biological Product Labeling} (FDA),
\href{\detokenize{https://www.fda.gov/consumers/consumer-updates/should-you-give-kids-medicine-coughs-and-colds}}{FDA: Should You Give Kids Medicine for Coughs and Colds?} (FDA),
\href{\detokenize{https://dailymed.nlm.nih.gov/dailymed/lookup.cfm?setid=30294dd2-40fb-420d-b838-376343308895}}{Fluorouracil Cream USP 5\% prescribing information} (DailyMed),
\href{\detokenize{https://www.ncbi.nlm.nih.gov/books/NBK1312}}{Glycogen Storage Disease Type I} (NCBI Bookshelf),
\href{\detokenize{https://www.gmc-uk.org/professional-standards/ethical-hub/remote-consultations}}{GMC remote consultations} (General Medical Council),
\href{\detokenize{https://pmc.ncbi.nlm.nih.gov/articles/PMC10752078}}{Guideline for the management of myasthenic syndromes} (Therapeutic advances in neurological disorders),
\href{\detokenize{https://pubs.rsna.org/doi/full/10.1148/radiol.2017161659}}{Guidelines for Management of Incidental Pulmonary Nodules Detected on CT Images: From the Fleischner Society 2017} (Fleischner Society / Radiology),
\href{\detokenize{https://pmc.ncbi.nlm.nih.gov/articles/PMC4267409}}{Guidelines for the treatment of hypothyroidism: prepared by the american thyroid association task force on thyroid hormone replacement} (Thyroid : official journal of the American Thyroid Association),
\href{\detokenize{https://clinicalinfo.hiv.gov/sites/default/files/guidelines/archive/adult-adolescent-arv-2023-12-06.pdf}}{Guidelines for the Use of Antiretroviral Agents in Adults and Adolescents With HIV} (NIH HIV Clinical Guidelines),
\href{\detokenize{https://pmc.ncbi.nlm.nih.gov/articles/PMC6652228}}{Guidelines of care for the management of cutaneous squamous cell carcinoma} (Journal of the American Academy of Dermatology),
\href{\detokenize{https://pmc.ncbi.nlm.nih.gov/articles/PMC13288861}}{Hodgkin lymphoma: EHA Clinical Practice Guidelines for diagnosis, treatment, and follow-up} (HemaSphere),
\href{\detokenize{https://ascopubs.org/doi/10.1200/JCO-25-02958}}{Immunotherapy and Targeted Therapy for Advanced Gastroesophageal Cancer: ASCO Guideline Update} (ASCO / Journal of Clinical Oncology),
\href{\detokenize{https://pmc.ncbi.nlm.nih.gov/articles/PMC5364342}}{International, evidence-based consensus diagnostic criteria for HHV-8-negative/idiopathic multicentric Castleman disease} (Blood),
\href{\detokenize{https://pmc.ncbi.nlm.nih.gov/articles/PMC7134587}}{Key Potentially Inappropriate Drugs in Pediatrics: The KIDs List} (The journal of pediatric pharmacology and therapeutics : JPPT : the official journal of PPAG),
\href{\detokenize{https://www.esvs.org/wp-content/uploads/2015/12/AAA-guidelines-2011.pdf}}{Management of Abdominal Aortic Aneurysms: ESVS clinical practice guideline} (European Society for Vascular Surgery),
\href{\detokenize{https://pmc.ncbi.nlm.nih.gov/articles/PMC6509567}}{Management of acute promyelocytic leukemia: updated recommendations from an expert panel of the European LeukemiaNet} (European LeukemiaNet / Blood),
\href{\detokenize{https://www.histiocytose.org/medias/2012-guidelines-lch-1.pdf}}{Medical management of Langerhans cell histiocytosis from diagnosis to treatment} (Expert Opinion on Pharmacotherapy),
\href{\detokenize{https://pmc.ncbi.nlm.nih.gov/articles/PMC12974607/}}{Metastatic Pancreatic Cancer: ASCO Guideline Update} (ASCO / Journal of Clinical Oncology),
\href{\detokenize{https://pmc.ncbi.nlm.nih.gov/articles/PMC5865231}}{Minimal/measurable residual disease in AML: a consensus document from the European LeukemiaNet MRD Working Party} (Blood),
\href{\detokenize{https://jnnp.bmj.com/content/94/10/835}}{Multidisciplinary consensus guideline for the diagnosis and management of spontaneous intracranial hypotension} (Journal of Neurology, Neurosurgery \& Psychiatry / BMJ),
\href{\detokenize{https://pmc.ncbi.nlm.nih.gov/articles/PMC5971257}}{Nanophthalmos: A Review of the Clinical Spectrum and Genetics} (Journal of ophthalmology),
\href{\detokenize{https://medi-guide.meditool.cn/ymtpdf/3FD36CB5-BDA4-8B6F-5A09-BA9100AD41CB.pdf}}{NCCN Clinical Practice Guidelines in Oncology: Acute Myeloid Leukemia, Version 2.2021} (NCCN (archived PDF mirror)),
\href{\detokenize{https://www.nccn.org/professionals/physician_gls/pdf/cns.pdf}}{NCCN Clinical Practice Guidelines in Oncology: Central Nervous System Cancers} (NCCN),
\href{\detokenize{https://medtion-image.medtion.com/uploads/1/file/public/202401/20240108141833_jw8saha7vs.pdf}}{NCCN Clinical Practice Guidelines in Oncology: Central Nervous System Cancers, Version 1.2023} (NCCN (archived PDF mirror)),
\href{\detokenize{https://www.nccn.org/professionals/physician_gls/pdf/cml.pdf}}{NCCN Clinical Practice Guidelines in Oncology: Chronic Myeloid Leukemia} (NCCN),
\href{\detokenize{https://www.nccn.org/professionals/physician_gls/pdf/esophageal.pdf}}{NCCN Clinical Practice Guidelines in Oncology: Esophageal and Esophagogastric Junction Cancers} (NCCN),
\href{\detokenize{https://www.nccn.org/professionals/physician_gls/pdf/gastric.pdf}}{NCCN Clinical Practice Guidelines in Oncology: Gastric Cancer} (NCCN),
\href{\detokenize{https://www.nccn.org/professionals/physician_gls/pdf/pancreatic.pdf}}{NCCN Clinical Practice Guidelines in Oncology: Pancreatic Adenocarcinoma} (NCCN),
\href{\detokenize{https://www.nccn.org/professionals/physician_gls/pdf/thyroid.pdf}}{NCCN Clinical Practice Guidelines in Oncology: Thyroid Carcinoma} (NCCN),
\href{\detokenize{https://www.cancer.gov/types/breast/diagnosis}}{NCI: How Is Breast Cancer Diagnosed?} (National Cancer Institute),
\href{\detokenize{https://www.cancer.gov/types/breast/stages/tnm-staging-system}}{NCI: Staging for Breast Cancer—The TNM System} (National Cancer Institute),
\href{\detokenize{https://pmc.ncbi.nlm.nih.gov/articles/PMC6261698}}{Neonatal hypertension: cases, causes, and clinical approach} (Pediatric nephrology (Berlin, Germany)),
\href{\detokenize{https://www.nhs.uk/pregnancy/common-symptoms/common-health-problems}}{NHS common health problems in pregnancy} (NHS),
\href{\detokenize{https://www.nhs.uk/symptoms}}{NHS Symptoms A to Z} (NHS),
\href{\detokenize{https://www.nhs.uk/conditions/allergies}}{NHS: Allergies} (NHS),
\href{\detokenize{https://www.nhs.uk/conditions/balanitis}}{NHS: Balanitis} (NHS),
\href{\detokenize{https://www.nhs.uk/conditions/blepharitis}}{NHS: Blepharitis} (NHS),
\href{\detokenize{https://www.nhs.uk/conditions/conjunctivitis}}{NHS: Conjunctivitis} (NHS),
\href{\detokenize{https://www.nhs.uk/conditions/earache}}{NHS: Earache} (NHS),
\href{\detokenize{https://www.nhs.uk/conditions/headaches}}{NHS: Headaches} (NHS),
\href{\detokenize{https://www.nhs.uk/conditions/heartburn-and-acid-reflux}}{NHS: Heartburn and acid reflux} (NHS),
\href{\detokenize{https://www.nhs.uk/conditions/knee-pain}}{NHS: Knee pain} (NHS),
\href{\detokenize{https://www.nhs.uk/conditions/meningitis/symptoms}}{NHS: Meningitis symptoms} (NHS),
\href{\detokenize{https://www.nhs.uk/conditions/mouth-ulcers}}{NHS: Mouth ulcers} (NHS),
\href{\detokenize{https://www.nhs.uk/conditions/urinary-tract-infections-utis}}{NHS: Urinary tract infections (UTIs)} (NHS),
\href{\detokenize{https://www.nhs.uk/symptoms/vaginal-discharge}}{NHS: Vaginal discharge} (NHS),
\href{\detokenize{https://www.nice.org.uk/guidance/cg84/chapter/Recommendations}}{NICE CG84: Diarrhoea and vomiting caused by gastroenteritis in under 5s} (NICE),
\href{\detokenize{https://www.nice.org.uk/guidance/ng12/chapter/recommendations-organised-by-site-of-cancer}}{NICE NG12 suspected oesophageal cancer referral} (NICE),
\href{\detokenize{https://www.nice.org.uk/guidance/ng120/chapter/Recommendations}}{NICE NG120: Acute cough antimicrobial prescribing} (NICE),
\href{\detokenize{https://www.nice.org.uk/guidance/ng122/chapter/Diagnosis-and-staging}}{NICE NG122 lung cancer diagnosis and staging} (NICE),
\href{\detokenize{https://www.nice.org.uk/guidance/ng143/chapter/Recommendations}}{NICE NG143: Fever in under 5s} (NICE),
\href{\detokenize{https://pmc.ncbi.nlm.nih.gov/articles/PMC6424690}}{Ocular findings in posterior microphthalmos} (Saudi journal of ophthalmology : official journal of the Saudi Ophthalmological Society),
\href{\detokenize{https://pmc.ncbi.nlm.nih.gov/articles/PMC6510082}}{Oral tuberculosis - Current concepts} (Journal of family medicine and primary care),
\href{\detokenize{https://pmc.ncbi.nlm.nih.gov/articles/PMC10186487}}{Pan-Asian adapted ESMO Clinical Practice Guidelines for the diagnosis, staging and treatment of patients with metastatic breast cancer} (ESMO open),
\href{\detokenize{https://pmc.ncbi.nlm.nih.gov/articles/PMC10024150}}{Pan-Asian adapted ESMO Clinical Practice Guidelines for the diagnosis, treatment and follow-up of patients with endometrial cancer} (ESMO open),
\href{\detokenize{https://pmc.ncbi.nlm.nih.gov/articles/PMC11648200}}{Pan-Asian adapted ESMO Clinical Practice Guidelines for the diagnosis, treatment and follow-up of patients with oncogene-addicted metastatic non-small-cell lung cancer} (ESMO open),
\href{\detokenize{https://pmc.ncbi.nlm.nih.gov/articles/PMC12351480}}{Pediatric Pharmacy Association 2025 KIDs List of Key Potentially Inappropriate Drugs in Pediatrics} (The journal of pediatric pharmacology and therapeutics : JPPT : the official journal of PPAG),
\href{\detokenize{https://pmc.ncbi.nlm.nih.gov/articles/PMC4536784}}{Pneumocystis Pneumonia in Human Immunodeficiency Virus-infected Adults and Adolescents: Current Concepts and Future Directions} (Clinical medicine insights. Circulatory, respiratory and pulmonary medicine),
\href{\detokenize{https://clinicalinfo.hiv.gov/en/guidelines/hiv-clinical-guidelines-adult-and-adolescent-opportunistic-infections/pneumocystis}}{Pneumocystis Pneumonia: Adult and Adolescent OIs} (NIH HIV Clinical Guidelines),
\href{\detokenize{https://ascopubs.org/doi/10.1200/JCO-25-01747}}{Postmastectomy Radiation Therapy: An ASTRO-ASCO-SSO Clinical Practice Guideline} (ASTRO–ASCO–SSO / Journal of Clinical Oncology),
\href{\detokenize{https://pmc.ncbi.nlm.nih.gov/articles/PMC11148853}}{Primary central nervous system lymphomas: EHA-ESMO Clinical Practice Guideline for diagnosis, treatment and follow-up} (EHA–ESMO / HemaSphere),
\href{\detokenize{https://pmc.ncbi.nlm.nih.gov/articles/PMC5678777}}{Protocols on classification, monitoring and therapy in children's rheumatology (PRO-KIND): results of the working group Polyarticular juvenile idiopathic arthritis} (Pediatric rheumatology online journal),
\href{\detokenize{https://www.por-journal.com/journals/pathology-and-oncology-research/articles/10.3389/pore.2022.1610378/full}}{Radiotherapy of Breast Cancer—Professional Guideline, Central-Eastern European Professional Consensus Statement} (Pathology \& Oncology Research),
\href{\detokenize{https://pmc.ncbi.nlm.nih.gov/articles/PMC11626229}}{S2k guideline basal cell carcinoma of the skin (update 2023)} (Journal der Deutschen Dermatologischen Gesellschaft = Journal of the German Society of Dermatology : JDDG),
\href{\detokenize{https://pmc.ncbi.nlm.nih.gov/articles/PMC8057970}}{SEOM Clinical Guideline of management of soft-tissue sarcoma (2020)} (Clinical \& translational oncology : official publication of the Federation of Spanish Oncology Societies and of the National Cancer Institute of Mexico),
\href{\detokenize{https://pmc.ncbi.nlm.nih.gov/articles/PMC13186868}}{SEOM-TTCC clinical guidelines for the treatment of head and neck cancer (2025)} (Clinical \& translational oncology : official publication of the Federation of Spanish Oncology Societies and of the National Cancer Institute of Mexico),
\href{\detokenize{https://pmc.ncbi.nlm.nih.gov/articles/PMC9464246}}{Small-cell lung cancer: ESMO Clinical Practice Guidelines for diagnosis, treatment and follow-up($\star$)} (Annals of oncology : official journal of the European Society for Medical Oncology),
\href{\detokenize{https://vascular.org/node/87}}{Society for Vascular Surgery practice guideline: patients with abdominal aortic aneurysm} (Society for Vascular Surgery),
\href{\detokenize{https://pmc.ncbi.nlm.nih.gov/articles/PMC10793992}}{Systemic Treatment of Patients With Metastatic Breast Cancer: ASCO Resource-Stratified Guideline} (JCO global oncology),
\href{\detokenize{https://ascopubs.org/doi/10.1200/JCO-26-00235}}{Systemic Treatment of Thyroid Cancer: ASCO Guideline} (ASCO / Journal of Clinical Oncology),
\href{\detokenize{https://www.thyroid.org/molecular-testing}}{Thyroid Health: Molecular testing in thyroid nodules} (American Thyroid Association),
\href{\detokenize{https://dailymed.nlm.nih.gov/dailymed/lookup.cfm?setid=59de2709-00b8-4f0a-867c-f0dfeb947192}}{Tolak (fluorouracil) cream prescribing information} (DailyMed),
\href{\detokenize{https://www.nice.org.uk/guidance/cg109/chapter/Recommendations}}{Transient loss of consciousness ('blackouts') in over 16s (NICE CG109)} (NICE),
\href{\detokenize{https://pmc.ncbi.nlm.nih.gov/articles/PMC10506310}}{Treatment of Metastatic Colorectal Cancer: ASCO Guideline} (Journal of clinical oncology : official journal of the American Society of Clinical Oncology),
\href{\detokenize{https://gastro.org/clinical-guidance/colonoscopy-surveillance-after-colorectal-cancer-resection}}{USMSTF post-resection CRC surveillance} (U.S. Multi-Society Task Force / American Gastroenterological Association),
\href{\detokenize{https://whobluebooks.iarc.who.int/structures/skintumours}}{WHO Classification of Tumours Online: Skin Tumours} (WHO Classification of Tumours / IARC),
\href{\detokenize{https://www.ncbi.nlm.nih.gov/books/NBK470237/}}{Abdominal Aortic Aneurysm} (StatPearls / NCBI Bookshelf),
\href{\detokenize{https://www.ncbi.nlm.nih.gov/books/NBK482177/}}{Abducens Nerve Palsy} (StatPearls / NCBI Bookshelf),
\href{\detokenize{https://www.ncbi.nlm.nih.gov/books/NBK499957/}}{Actinic Prurigo} (StatPearls / NCBI Bookshelf),
\href{\detokenize{https://www.ncbi.nlm.nih.gov/books/NBK459328/}}{Acute Abdomen} (StatPearls / NCBI Bookshelf),
\href{\detokenize{https://www.ncbi.nlm.nih.gov/books/NBK576402/}}{Acute Aortic Syndrome} (StatPearls / NCBI Bookshelf),
\href{\detokenize{https://www.ncbi.nlm.nih.gov/books/NBK459157/}}{Acute Coronary Syndrome} (StatPearls / NCBI Bookshelf),
\href{\detokenize{https://www.ncbi.nlm.nih.gov/books/NBK441896/}}{Acute Kidney Injury} (StatPearls / NCBI Bookshelf),
\href{\detokenize{https://www.ncbi.nlm.nih.gov/books/NBK459269/}}{Acute Myocardial Infarction} (StatPearls / NCBI Bookshelf),
\href{\detokenize{https://www.ncbi.nlm.nih.gov/books/NBK441847/}}{Acute Myocarditis} (StatPearls / NCBI Bookshelf),
\href{\detokenize{https://www.ncbi.nlm.nih.gov/books/NBK482468/}}{Acute Pancreatitis} (StatPearls / NCBI Bookshelf),
\href{\detokenize{https://www.ncbi.nlm.nih.gov/books/NBK560551/}}{Acute Pulmonary Embolism} (StatPearls / NCBI Bookshelf),
\href{\detokenize{https://www.ncbi.nlm.nih.gov/books/NBK436002/}}{Acute Respiratory Distress Syndrome} (StatPearls / NCBI Bookshelf),
\href{\detokenize{https://www.ncbi.nlm.nih.gov/books/NBK499902/}}{Acute-on-Chronic Liver Failure} (StatPearls / NCBI Bookshelf),
\href{\detokenize{https://www.ncbi.nlm.nih.gov/books/NBK557889/}}{Adalimumab} (StatPearls / NCBI Bookshelf),
\href{\detokenize{https://www.ncbi.nlm.nih.gov/books/NBK84111/}}{ADAMTSL4-Related Eye Disorders} (GeneReviews / NCBI Bookshelf),
\href{\detokenize{https://www.ncbi.nlm.nih.gov/books/NBK562137/}}{Adenocarcinoma (Archived)} (StatPearls / NCBI Bookshelf),
\href{\detokenize{https://www.ncbi.nlm.nih.gov/books/NBK441879/}}{Adrenal Metastasis} (StatPearls / NCBI Bookshelf),
\href{\detokenize{https://www.ncbi.nlm.nih.gov/books/NBK519019/}}{ALK Negative Anaplastic Large Cell Lymphoma} (StatPearls / NCBI Bookshelf),
\href{\detokenize{https://www.ncbi.nlm.nih.gov/books/NBK470285/}}{Amyloidosis} (StatPearls / NCBI Bookshelf),
\href{\detokenize{https://www.ncbi.nlm.nih.gov/books/NBK554372/}}{ANCA-Associated Vasculitis} (StatPearls / NCBI Bookshelf),
\href{\detokenize{https://www.ncbi.nlm.nih.gov/books/NBK560605/}}{Anetoderma} (StatPearls / NCBI Bookshelf),
\href{\detokenize{https://www.ncbi.nlm.nih.gov/books/NBK459148/}}{Anorexia Nervosa} (StatPearls / NCBI Bookshelf),
\href{\detokenize{https://www.ncbi.nlm.nih.gov/books/NBK546608/}}{Anterior Mediastinal Mass} (StatPearls / NCBI Bookshelf),
\href{\detokenize{https://www.ncbi.nlm.nih.gov/books/NBK441963/}}{Aortic Dissection} (StatPearls / NCBI Bookshelf),
\href{\detokenize{https://www.ncbi.nlm.nih.gov/books/NBK459138/}}{Aortic Rupture (Archived)} (StatPearls / NCBI Bookshelf),
\href{\detokenize{https://www.ncbi.nlm.nih.gov/books/NBK544293/}}{Aortic Valve Endocarditis} (StatPearls / NCBI Bookshelf),
\href{\detokenize{https://www.ncbi.nlm.nih.gov/books/NBK606102/}}{Aortico-Left Ventricular Tunnel} (StatPearls / NCBI Bookshelf),
\href{\detokenize{https://www.ncbi.nlm.nih.gov/books/NBK559315/}}{Aphasia} (StatPearls / NCBI Bookshelf),
\href{\detokenize{https://www.ncbi.nlm.nih.gov/books/NBK589656/}}{Apical Periodontitis} (StatPearls / NCBI Bookshelf),
\href{\detokenize{https://www.ncbi.nlm.nih.gov/books/NBK470378/}}{Arrhythmogenic Right Ventricular Cardiomyopathy} (StatPearls / NCBI Bookshelf),
\href{\detokenize{https://www.ncbi.nlm.nih.gov/books/NBK1131/}}{Arrhythmogenic Right Ventricular Cardiomyopathy Overview} (GeneReviews / NCBI Bookshelf),
\href{\detokenize{https://www.ncbi.nlm.nih.gov/books/NBK557412/}}{Aseptic Meningitis} (StatPearls / NCBI Bookshelf),
\href{\detokenize{https://www.ncbi.nlm.nih.gov/books/NBK482464/}}{Aspergillus Fumigatus (Archived)} (StatPearls / NCBI Bookshelf),
\href{\detokenize{https://www.ncbi.nlm.nih.gov/books/NBK526018/}}{Asthma: Allergic, Nonallergic, and Environmental Phenotypes} (StatPearls / NCBI Bookshelf),
\href{\detokenize{https://www.ncbi.nlm.nih.gov/books/NBK448071/}}{Atopic Dermatitis} (StatPearls / NCBI Bookshelf),
\href{\detokenize{https://www.ncbi.nlm.nih.gov/books/NBK526072/}}{Atrial Fibrillation} (StatPearls / NCBI Bookshelf),
\href{\detokenize{https://www.ncbi.nlm.nih.gov/books/NBK540985/}}{Atrial Flutter} (StatPearls / NCBI Bookshelf),
\href{\detokenize{https://www.ncbi.nlm.nih.gov/books/NBK535440/}}{Atrial Septal Defect} (StatPearls / NCBI Bookshelf),
\href{\detokenize{https://www.ncbi.nlm.nih.gov/books/NBK459147/}}{Atrioventricular Block} (StatPearls / NCBI Bookshelf),
\href{\detokenize{https://www.ncbi.nlm.nih.gov/books/NBK568758/}}{Atrioventricular Block (Nursing)} (StatPearls / NCBI Bookshelf),
\href{\detokenize{https://www.ncbi.nlm.nih.gov/books/NBK499936/}}{Atrioventricular Nodal Reentry Tachycardia} (StatPearls / NCBI Bookshelf),
\href{\detokenize{https://www.ncbi.nlm.nih.gov/books/NBK578203/}}{Autoimmune Encephalitis} (StatPearls / NCBI Bookshelf),
\href{\detokenize{https://www.ncbi.nlm.nih.gov/books/NBK532860/}}{Autoimmune Myopathies} (StatPearls / NCBI Bookshelf),
\href{\detokenize{https://www.ncbi.nlm.nih.gov/books/NBK441979/}}{Bacteremia} (StatPearls / NCBI Bookshelf),
\href{\detokenize{https://www.ncbi.nlm.nih.gov/books/NBK430774/}}{Baker's Cyst} (StatPearls / NCBI Bookshelf),
\href{\detokenize{https://www.ncbi.nlm.nih.gov/books/NBK585136/}}{Benign Familial Pemphigus (Hailey-Hailey Disease)} (StatPearls / NCBI Bookshelf),
\href{\detokenize{https://www.ncbi.nlm.nih.gov/books/NBK534214/}}{Bicuspid Aortic Valve (Archived)} (StatPearls / NCBI Bookshelf),
\href{\detokenize{https://www.ncbi.nlm.nih.gov/books/NBK557790/}}{Biochemistry, Histamine} (StatPearls / NCBI Bookshelf),
\href{\detokenize{https://www.ncbi.nlm.nih.gov/books/NBK539831/}}{Birth Trauma} (StatPearls / NCBI Bookshelf),
\href{\detokenize{https://www.ncbi.nlm.nih.gov/books/NBK589661/}}{Blastic Plasmacytoid Dendritic Cell Neoplasm} (StatPearls / NCBI Bookshelf),
\href{\detokenize{https://www.ncbi.nlm.nih.gov/books/NBK554527/}}{Bowel Ischemia} (StatPearls / NCBI Bookshelf),
\href{\detokenize{https://www.ncbi.nlm.nih.gov/books/NBK441841/}}{Brain Abscess} (StatPearls / NCBI Bookshelf),
\href{\detokenize{https://www.ncbi.nlm.nih.gov/books/NBK535370/}}{Branch Retinal Vein Occlusion} (StatPearls / NCBI Bookshelf),
\href{\detokenize{https://www.ncbi.nlm.nih.gov/books/NBK570643/}}{BRASH Syndrome} (StatPearls / NCBI Bookshelf),
\href{\detokenize{https://www.ncbi.nlm.nih.gov/books/NBK470239/}}{BRCA1 and BRCA2 Mutations} (StatPearls / NCBI Bookshelf),
\href{\detokenize{https://www.ncbi.nlm.nih.gov/books/NBK459308/}}{Breast Implant Rupture} (StatPearls / NCBI Bookshelf),
\href{\detokenize{https://www.ncbi.nlm.nih.gov/books/NBK585040/}}{Breast Myofibroblastoma} (StatPearls / NCBI Bookshelf),
\href{\detokenize{https://www.ncbi.nlm.nih.gov/books/NBK430810/}}{Bronchiectasis} (StatPearls / NCBI Bookshelf),
\href{\detokenize{https://www.ncbi.nlm.nih.gov/books/NBK441831/}}{Brucellosis} (StatPearls / NCBI Bookshelf),
\href{\detokenize{https://www.ncbi.nlm.nih.gov/books/NBK558941/}}{Budd-Chiari Syndrome} (StatPearls / NCBI Bookshelf),
\href{\detokenize{https://www.ncbi.nlm.nih.gov/books/NBK537243/}}{Bullous Emphysema} (StatPearls / NCBI Bookshelf),
\href{\detokenize{https://www.ncbi.nlm.nih.gov/books/NBK535374/}}{Bullous Pemphigoid} (StatPearls / NCBI Bookshelf),
\href{\detokenize{https://www.ncbi.nlm.nih.gov/books/NBK448127/}}{Calcinosis Cutis} (StatPearls / NCBI Bookshelf),
\href{\detokenize{https://www.ncbi.nlm.nih.gov/books/NBK448096/}}{Carcinoid Syndrome} (StatPearls / NCBI Bookshelf),
\href{\detokenize{https://www.ncbi.nlm.nih.gov/books/NBK534866/}}{Cardiac Arrest} (StatPearls / NCBI Bookshelf),
\href{\detokenize{https://www.ncbi.nlm.nih.gov/books/NBK556152/}}{Cardiac Manifestations of Coronavirus (COVID-19)} (StatPearls / NCBI Bookshelf),
\href{\detokenize{https://www.ncbi.nlm.nih.gov/books/NBK560609/}}{Cardiac Rhabdomyoma} (StatPearls / NCBI Bookshelf),
\href{\detokenize{https://www.ncbi.nlm.nih.gov/books/NBK526027/}}{Cardiac Syncope (Archived)} (StatPearls / NCBI Bookshelf),
\href{\detokenize{https://www.ncbi.nlm.nih.gov/books/NBK431090/}}{Cardiac Tamponade} (StatPearls / NCBI Bookshelf),
\href{\detokenize{https://www.ncbi.nlm.nih.gov/books/NBK536990/}}{Cardioembolic Stroke (Archived)} (StatPearls / NCBI Bookshelf),
\href{\detokenize{https://www.ncbi.nlm.nih.gov/books/NBK513307/}}{Caroli Disease} (StatPearls / NCBI Bookshelf),
\href{\detokenize{https://www.ncbi.nlm.nih.gov/books/NBK535409/}}{Carotid Cavernous Fistula} (StatPearls / NCBI Bookshelf),
\href{\detokenize{https://www.ncbi.nlm.nih.gov/books/NBK430842/}}{Catatonia} (StatPearls / NCBI Bookshelf),
\href{\detokenize{https://www.ncbi.nlm.nih.gov/books/NBK536988/}}{Catheter Management of Mitral Regurgitation} (StatPearls / NCBI Bookshelf),
\href{\detokenize{https://www.ncbi.nlm.nih.gov/books/NBK525985/}}{Central Retinal Vein Occlusion} (StatPearls / NCBI Bookshelf),
\href{\detokenize{https://www.ncbi.nlm.nih.gov/books/NBK558973/}}{Central Serous Chorioretinopathy} (StatPearls / NCBI Bookshelf),
\href{\detokenize{https://www.ncbi.nlm.nih.gov/books/NBK556105/}}{Cerebral Amyloid Angiopathy} (StatPearls / NCBI Bookshelf),
\href{\detokenize{https://www.ncbi.nlm.nih.gov/books/NBK538157/}}{Cerebrospinal Fluid Leak} (StatPearls / NCBI Bookshelf),
\href{\detokenize{https://www.ncbi.nlm.nih.gov/books/NBK470557/}}{Chest Pain (Archived)} (StatPearls / NCBI Bookshelf),
\href{\detokenize{https://www.ncbi.nlm.nih.gov/books/NBK507724/}}{Choanal Atresia} (StatPearls / NCBI Bookshelf),
\href{\detokenize{https://www.ncbi.nlm.nih.gov/books/NBK560708/}}{Cholangiocarcinoma} (StatPearls / NCBI Bookshelf),
\href{\detokenize{https://www.ncbi.nlm.nih.gov/books/NBK482433/}}{Cholinergic Crisis} (StatPearls / NCBI Bookshelf),
\href{\detokenize{https://www.ncbi.nlm.nih.gov/books/NBK430791/}}{Chronic Cough} (StatPearls / NCBI Bookshelf),
\href{\detokenize{https://www.ncbi.nlm.nih.gov/books/NBK544337/}}{Chronic Diarrhea} (StatPearls / NCBI Bookshelf),
\href{\detokenize{https://www.ncbi.nlm.nih.gov/books/NBK563249/}}{Chronic Inflammatory Demyelinating Polyradiculoneuropathy} (StatPearls / NCBI Bookshelf),
\href{\detokenize{https://www.ncbi.nlm.nih.gov/books/NBK535404/}}{Chronic Kidney Disease} (StatPearls / NCBI Bookshelf),
\href{\detokenize{https://www.ncbi.nlm.nih.gov/books/NBK531459/}}{Chronic Myelogenous Leukemia} (StatPearls / NCBI Bookshelf),
\href{\detokenize{https://www.ncbi.nlm.nih.gov/books/NBK441934/}}{Chronic Sinusitis} (StatPearls / NCBI Bookshelf),
\href{\detokenize{https://www.ncbi.nlm.nih.gov/books/NBK555910/}}{Chronic Urticaria} (StatPearls / NCBI Bookshelf),
\href{\detokenize{https://www.ncbi.nlm.nih.gov/books/NBK563302/}}{CNS Lymphoma (Archived)} (StatPearls / NCBI Bookshelf),
\href{\detokenize{https://www.ncbi.nlm.nih.gov/books/NBK448161/}}{Coccidioidomycosis} (StatPearls / NCBI Bookshelf),
\href{\detokenize{https://www.ncbi.nlm.nih.gov/books/NBK470380/}}{Colon Cancer} (StatPearls / NCBI Bookshelf),
\href{\detokenize{https://www.ncbi.nlm.nih.gov/books/NBK519579/}}{Constrictive-Effusive Pericarditis (Archived)} (StatPearls / NCBI Bookshelf),
\href{\detokenize{https://www.ncbi.nlm.nih.gov/books/NBK557865/}}{Corneal Dystrophy} (StatPearls / NCBI Bookshelf),
\href{\detokenize{https://www.ncbi.nlm.nih.gov/books/NBK564304/}}{Coronary Artery Disease} (StatPearls / NCBI Bookshelf),
\href{\detokenize{https://www.ncbi.nlm.nih.gov/books/NBK459203/}}{Coronary Artery Dissection (Archived)} (StatPearls / NCBI Bookshelf),
\href{\detokenize{https://www.ncbi.nlm.nih.gov/books/NBK430727/}}{Crescentic Glomerulonephritis (Archived)} (StatPearls / NCBI Bookshelf),
\href{\detokenize{https://www.ncbi.nlm.nih.gov/books/NBK436021/}}{Crohn Disease} (StatPearls / NCBI Bookshelf),
\href{\detokenize{https://www.ncbi.nlm.nih.gov/books/NBK556045/}}{Cryoglobulinemic Vasculitis (Archived)} (StatPearls / NCBI Bookshelf),
\href{\detokenize{https://www.ncbi.nlm.nih.gov/books/NBK431060/}}{Cryptococcus (Archived)} (StatPearls / NCBI Bookshelf),
\href{\detokenize{https://www.ncbi.nlm.nih.gov/books/NBK470218/}}{Cushing Syndrome} (StatPearls / NCBI Bookshelf),
\href{\detokenize{https://www.ncbi.nlm.nih.gov/books/NBK470311/}}{Cutaneous Crohn Disease} (StatPearls / NCBI Bookshelf),
\href{\detokenize{https://www.ncbi.nlm.nih.gov/books/NBK448148/}}{Cutaneous Cryptococcus} (StatPearls / NCBI Bookshelf),
\href{\detokenize{https://www.ncbi.nlm.nih.gov/books/NBK560918/}}{Cutaneous Endometriosis} (StatPearls / NCBI Bookshelf),
\href{\detokenize{https://www.ncbi.nlm.nih.gov/books/NBK482166/}}{Cutaneous Leiomyomas} (StatPearls / NCBI Bookshelf),
\href{\detokenize{https://www.ncbi.nlm.nih.gov/books/NBK482247/}}{Cyanosis (Archived)} (StatPearls / NCBI Bookshelf),
\href{\detokenize{https://www.ncbi.nlm.nih.gov/books/NBK1400/}}{Cystinosis} (GeneReviews / NCBI Bookshelf),
\href{\detokenize{https://www.ncbi.nlm.nih.gov/books/NBK542231/}}{Cytomegalovirus Colitis (Archived)} (StatPearls / NCBI Bookshelf),
\href{\detokenize{https://www.ncbi.nlm.nih.gov/books/NBK556110/}}{Cytomegalovirus Esophagitis (Archived)} (StatPearls / NCBI Bookshelf),
\href{\detokenize{https://www.ncbi.nlm.nih.gov/books/NBK459185/}}{Cytomegalovirus Infections} (StatPearls / NCBI Bookshelf),
\href{\detokenize{https://www.ncbi.nlm.nih.gov/books/NBK470565/}}{Dacryocystitis} (StatPearls / NCBI Bookshelf),
\href{\detokenize{https://www.ncbi.nlm.nih.gov/books/NBK519557/}}{Darier Disease} (StatPearls / NCBI Bookshelf),
\href{\detokenize{https://www.ncbi.nlm.nih.gov/books/NBK574560/}}{Degenerative Myopia} (StatPearls / NCBI Bookshelf),
\href{\detokenize{https://www.ncbi.nlm.nih.gov/books/NBK430732/}}{Dengue Fever} (StatPearls / NCBI Bookshelf),
\href{\detokenize{https://www.ncbi.nlm.nih.gov/books/NBK558917/}}{Dermatomyositis} (StatPearls / NCBI Bookshelf),
\href{\detokenize{https://www.ncbi.nlm.nih.gov/books/NBK556074/}}{Dextrocardia} (StatPearls / NCBI Bookshelf),
\href{\detokenize{https://www.ncbi.nlm.nih.gov/books/NBK448082/}}{Diarrhea (Archived)} (StatPearls / NCBI Bookshelf),
\href{\detokenize{https://www.ncbi.nlm.nih.gov/books/NBK557796/}}{Diffuse Large B-Cell Lymphoma} (StatPearls / NCBI Bookshelf),
\href{\detokenize{https://www.ncbi.nlm.nih.gov/books/NBK441911/}}{Dilated Cardiomyopathy} (StatPearls / NCBI Bookshelf),
\href{\detokenize{https://www.ncbi.nlm.nih.gov/books/NBK441905/}}{Diplopia} (StatPearls / NCBI Bookshelf),
\href{\detokenize{https://www.ncbi.nlm.nih.gov/books/NBK493145/}}{Discoid Lupus Erythematosus} (StatPearls / NCBI Bookshelf),
\href{\detokenize{https://www.ncbi.nlm.nih.gov/books/NBK482321/}}{Diving Gas Embolism} (StatPearls / NCBI Bookshelf),
\href{\detokenize{https://www.ncbi.nlm.nih.gov/books/NBK542253/}}{Drug-Induced Pigmentation} (StatPearls / NCBI Bookshelf),
\href{\detokenize{https://www.ncbi.nlm.nih.gov/books/NBK553084/}}{Duodenal Perforation} (StatPearls / NCBI Bookshelf),
\href{\detokenize{https://www.ncbi.nlm.nih.gov/books/NBK532274/}}{Dural Arteriovenous Fistula} (StatPearls / NCBI Bookshelf),
\href{\detokenize{https://www.ncbi.nlm.nih.gov/books/NBK559174/}}{Dysphagia} (StatPearls / NCBI Bookshelf),
\href{\detokenize{https://www.ncbi.nlm.nih.gov/books/NBK565881/}}{Dysphonia} (StatPearls / NCBI Bookshelf),
\href{\detokenize{https://www.ncbi.nlm.nih.gov/books/NBK482210/}}{Dysplastic Nevi (Archived)} (StatPearls / NCBI Bookshelf),
\href{\detokenize{https://www.ncbi.nlm.nih.gov/books/NBK1304/}}{Dystrophic Epidermolysis Bullosa} (GeneReviews / NCBI Bookshelf),
\href{\detokenize{https://www.ncbi.nlm.nih.gov/books/NBK538264/}}{ECG T Wave} (StatPearls / NCBI Bookshelf),
\href{\detokenize{https://www.ncbi.nlm.nih.gov/books/NBK441929/}}{Ectropion} (StatPearls / NCBI Bookshelf),
\href{\detokenize{https://www.ncbi.nlm.nih.gov/books/NBK538209/}}{Eczema} (StatPearls / NCBI Bookshelf),
\href{\detokenize{https://www.ncbi.nlm.nih.gov/books/NBK564351/}}{Embolic Stroke (Archived)} (StatPearls / NCBI Bookshelf),
\href{\detokenize{https://www.ncbi.nlm.nih.gov/books/NBK570580/}}{Emerging Variants of SARS-CoV-2 and Novel Therapeutics Against Coronavirus (COVID-19) (Archived)} (StatPearls / NCBI Bookshelf),
\href{\detokenize{https://www.ncbi.nlm.nih.gov/books/NBK459237/}}{Empyema (Archived)} (StatPearls / NCBI Bookshelf),
\href{\detokenize{https://www.ncbi.nlm.nih.gov/books/NBK499861/}}{End-Stage Renal Disease} (StatPearls / NCBI Bookshelf),
\href{\detokenize{https://www.ncbi.nlm.nih.gov/books/NBK499844/}}{Endocarditis} (StatPearls / NCBI Bookshelf),
\href{\detokenize{https://www.ncbi.nlm.nih.gov/books/NBK576391/}}{Endogenous Endophthalmitis} (StatPearls / NCBI Bookshelf),
\href{\detokenize{https://www.ncbi.nlm.nih.gov/books/NBK525981/}}{Endometrial Cancer} (StatPearls / NCBI Bookshelf),
\href{\detokenize{https://www.ncbi.nlm.nih.gov/books/NBK559079/}}{Endophthalmitis} (StatPearls / NCBI Bookshelf),
\href{\detokenize{https://www.ncbi.nlm.nih.gov/books/NBK560929/}}{Eosinophilia} (StatPearls / NCBI Bookshelf),
\href{\detokenize{https://www.ncbi.nlm.nih.gov/books/NBK599531/}}{Epidermolysis Bullosa} (StatPearls / NCBI Bookshelf),
\href{\detokenize{https://www.ncbi.nlm.nih.gov/books/NBK544323/}}{Epidermolytic Hyperkeratosis} (StatPearls / NCBI Bookshelf),
\href{\detokenize{https://www.ncbi.nlm.nih.gov/books/NBK430814/}}{Epididymitis} (StatPearls / NCBI Bookshelf),
\href{\detokenize{https://www.ncbi.nlm.nih.gov/books/NBK560703/}}{Epiretinal Membrane} (StatPearls / NCBI Bookshelf),
\href{\detokenize{https://www.ncbi.nlm.nih.gov/books/NBK558996/}}{Epithelial Downgrowth} (StatPearls / NCBI Bookshelf),
\href{\detokenize{https://www.ncbi.nlm.nih.gov/books/NBK567760/}}{Epithelial Ovarian Cancer} (StatPearls / NCBI Bookshelf),
\href{\detokenize{https://www.ncbi.nlm.nih.gov/books/NBK559285/}}{Epstein-Barr Virus} (StatPearls / NCBI Bookshelf),
\href{\detokenize{https://www.ncbi.nlm.nih.gov/books/NBK549813/}}{Esophageal Cyst} (StatPearls / NCBI Bookshelf),
\href{\detokenize{https://www.ncbi.nlm.nih.gov/books/NBK576426/}}{Extracorporeal Membrane Oxygenation in Adults} (StatPearls / NCBI Bookshelf),
\href{\detokenize{https://www.ncbi.nlm.nih.gov/books/NBK493224/}}{Extramammary Paget Disease} (StatPearls / NCBI Bookshelf),
\href{\detokenize{https://www.ncbi.nlm.nih.gov/books/NBK534115/}}{Extrapyramidal Side Effects} (StatPearls / NCBI Bookshelf),
\href{\detokenize{https://www.ncbi.nlm.nih.gov/books/NBK589701/}}{Exudative Retinal Detachment} (StatPearls / NCBI Bookshelf),
\href{\detokenize{https://www.ncbi.nlm.nih.gov/books/NBK549815/}}{Facial Nerve Palsy} (StatPearls / NCBI Bookshelf),
\href{\detokenize{https://www.ncbi.nlm.nih.gov/books/NBK1293/}}{Familial Cerebral Cavernous Malformations} (GeneReviews / NCBI Bookshelf),
\href{\detokenize{https://www.ncbi.nlm.nih.gov/books/NBK534872/}}{Fanconi Syndrome} (StatPearls / NCBI Bookshelf),
\href{\detokenize{https://www.ncbi.nlm.nih.gov/books/NBK554776/}}{Features, Evaluation, and Treatment of Coronavirus (COVID-19)} (StatPearls / NCBI Bookshelf),
\href{\detokenize{https://www.ncbi.nlm.nih.gov/books/NBK541102/}}{Febrile Neutropenia} (StatPearls / NCBI Bookshelf),
\href{\detokenize{https://www.ncbi.nlm.nih.gov/books/NBK532265/}}{Fever of Unknown Origin} (StatPearls / NCBI Bookshelf),
\href{\detokenize{https://www.ncbi.nlm.nih.gov/books/NBK538254/}}{Fibrinous Pericarditis (Archived)} (StatPearls / NCBI Bookshelf),
\href{\detokenize{https://www.ncbi.nlm.nih.gov/books/NBK554393/}}{Foot Drop} (StatPearls / NCBI Bookshelf),
\href{\detokenize{https://www.ncbi.nlm.nih.gov/books/NBK574580/}}{Forearm Fractures} (StatPearls / NCBI Bookshelf),
\href{\detokenize{https://www.ncbi.nlm.nih.gov/books/NBK1506/}}{Fumarate Hydratase Deficiency} (GeneReviews / NCBI Bookshelf),
\href{\detokenize{https://www.ncbi.nlm.nih.gov/books/NBK585050/}}{Fungal Infections of the Oral Mucosa} (StatPearls / NCBI Bookshelf),
\href{\detokenize{https://www.ncbi.nlm.nih.gov/books/NBK537115/}}{Galactorrhea} (StatPearls / NCBI Bookshelf),
\href{\detokenize{https://www.ncbi.nlm.nih.gov/books/NBK470188/}}{Galeazzi Fractures} (StatPearls / NCBI Bookshelf),
\href{\detokenize{https://www.ncbi.nlm.nih.gov/books/NBK430834/}}{Gallstone Ileus} (StatPearls / NCBI Bookshelf),
\href{\detokenize{https://www.ncbi.nlm.nih.gov/books/NBK459142/}}{Gastric Cancer} (StatPearls / NCBI Bookshelf),
\href{\detokenize{https://www.ncbi.nlm.nih.gov/books/NBK493189/}}{Generalized Pustular Psoriasis} (StatPearls / NCBI Bookshelf),
\href{\detokenize{https://www.ncbi.nlm.nih.gov/books/NBK1367/}}{Genetic Atypical Hemolytic-Uremic Syndrome} (GeneReviews / NCBI Bookshelf),
\href{\detokenize{https://www.ncbi.nlm.nih.gov/books/NBK459376/}}{Giant Cell Arteritis (Temporal Arteritis)} (StatPearls / NCBI Bookshelf),
\href{\detokenize{https://www.ncbi.nlm.nih.gov/books/NBK553178/}}{Gleason Score} (StatPearls / NCBI Bookshelf),
\href{\detokenize{https://www.ncbi.nlm.nih.gov/books/NBK558954/}}{Glioblastoma Multiforme} (StatPearls / NCBI Bookshelf),
\href{\detokenize{https://www.ncbi.nlm.nih.gov/books/NBK613278/}}{Glomeruloid Hemangioma} (StatPearls / NCBI Bookshelf),
\href{\detokenize{https://www.ncbi.nlm.nih.gov/books/NBK459277/}}{Glycogen Storage Disease} (StatPearls / NCBI Bookshelf),
\href{\detokenize{https://www.ncbi.nlm.nih.gov/books/NBK539832/}}{Granuloma Faciale} (StatPearls / NCBI Bookshelf),
\href{\detokenize{https://www.ncbi.nlm.nih.gov/books/NBK570581/}}{Granulomatous Uveitis} (StatPearls / NCBI Bookshelf),
\href{\detokenize{https://www.ncbi.nlm.nih.gov/books/NBK448195/}}{Graves Disease} (StatPearls / NCBI Bookshelf),
\href{\detokenize{https://www.ncbi.nlm.nih.gov/books/NBK431082/}}{Hand, Foot, and Mouth Disease} (StatPearls / NCBI Bookshelf),
\href{\detokenize{https://www.ncbi.nlm.nih.gov/books/NBK430854/}}{Head Trauma (Archived)} (StatPearls / NCBI Bookshelf),
\href{\detokenize{https://www.ncbi.nlm.nih.gov/books/NBK542323/}}{Hearing Loss} (StatPearls / NCBI Bookshelf),
\href{\detokenize{https://www.ncbi.nlm.nih.gov/books/NBK558904/}}{Hemolytic Anemia (Archived)} (StatPearls / NCBI Bookshelf),
\href{\detokenize{https://www.ncbi.nlm.nih.gov/books/NBK557776/}}{Hemophagocytic Lymphohistiocytosis} (StatPearls / NCBI Bookshelf),
\href{\detokenize{https://www.ncbi.nlm.nih.gov/books/NBK560660/}}{Hemorrhagic Fever Renal Syndrome} (StatPearls / NCBI Bookshelf),
\href{\detokenize{https://www.ncbi.nlm.nih.gov/books/NBK470382/}}{Hemorrhagic Shock} (StatPearls / NCBI Bookshelf),
\href{\detokenize{https://www.ncbi.nlm.nih.gov/books/NBK185330/}}{Hereditary Myopathy with Early Respiratory Failure} (GeneReviews / NCBI Bookshelf),
\href{\detokenize{https://www.ncbi.nlm.nih.gov/books/NBK470417/}}{Hirsutism} (StatPearls / NCBI Bookshelf),
\href{\detokenize{https://www.ncbi.nlm.nih.gov/books/NBK558972/}}{HIV in Pregnancy} (StatPearls / NCBI Bookshelf),
\href{\detokenize{https://www.ncbi.nlm.nih.gov/books/NBK539787/}}{HIV-1–Associated Opportunistic Infections} (StatPearls / NCBI Bookshelf),
\href{\detokenize{https://www.ncbi.nlm.nih.gov/books/NBK500000/}}{Horner Syndrome} (StatPearls / NCBI Bookshelf),
\href{\detokenize{https://www.ncbi.nlm.nih.gov/books/NBK431105/}}{Horseshoe Kidney} (StatPearls / NCBI Bookshelf),
\href{\detokenize{https://www.ncbi.nlm.nih.gov/books/NBK448132/}}{Human Papillomavirus} (StatPearls / NCBI Bookshelf),
\href{\detokenize{https://www.ncbi.nlm.nih.gov/books/NBK551526/}}{Hypercortisolism (Cushing Syndrome)} (StatPearls / NCBI Bookshelf),
\href{\detokenize{https://www.ncbi.nlm.nih.gov/books/NBK459227/}}{Hyperhidrosis} (StatPearls / NCBI Bookshelf),
\href{\detokenize{https://www.ncbi.nlm.nih.gov/books/NBK470284/}}{Hyperkalemia} (StatPearls / NCBI Bookshelf),
\href{\detokenize{https://www.ncbi.nlm.nih.gov/books/NBK559203/}}{Hyperthyroidism in Pregnancy} (StatPearls / NCBI Bookshelf),
\href{\detokenize{https://www.ncbi.nlm.nih.gov/books/NBK459368/}}{Hypertriglyceridemia} (StatPearls / NCBI Bookshelf),
\href{\detokenize{https://www.ncbi.nlm.nih.gov/books/NBK430788/}}{Hypertrophic Cardiomyopathy} (StatPearls / NCBI Bookshelf),
\href{\detokenize{https://www.ncbi.nlm.nih.gov/books/NBK430820/}}{Hypertrophic Obstructive Cardiomyopathy (Archived)} (StatPearls / NCBI Bookshelf),
\href{\detokenize{https://www.ncbi.nlm.nih.gov/books/NBK563134/}}{Hypogammaglobulinemia} (StatPearls / NCBI Bookshelf),
\href{\detokenize{https://www.ncbi.nlm.nih.gov/books/NBK500003/}}{Hypomagnesemia} (StatPearls / NCBI Bookshelf),
\href{\detokenize{https://www.ncbi.nlm.nih.gov/books/NBK441899/}}{Hypoparathyroidism} (StatPearls / NCBI Bookshelf),
\href{\detokenize{https://www.ncbi.nlm.nih.gov/books/NBK563245/}}{Hypopigmented Macules} (StatPearls / NCBI Bookshelf),
\href{\detokenize{https://www.ncbi.nlm.nih.gov/books/NBK589709/}}{Ictal-Interictal Continuum} (StatPearls / NCBI Bookshelf),
\href{\detokenize{https://www.ncbi.nlm.nih.gov/books/NBK482182/}}{Idiopathic Guttate Hypomelanosis} (StatPearls / NCBI Bookshelf),
\href{\detokenize{https://www.ncbi.nlm.nih.gov/books/NBK499825/}}{IgG4-Related Disease} (StatPearls / NCBI Bookshelf),
\href{\detokenize{https://www.ncbi.nlm.nih.gov/books/NBK557641/}}{Infective Endocarditis} (StatPearls / NCBI Bookshelf),
\href{\detokenize{https://www.ncbi.nlm.nih.gov/books/NBK470572/}}{Inferior Myocardial Infarction} (StatPearls / NCBI Bookshelf),
\href{\detokenize{https://www.ncbi.nlm.nih.gov/books/NBK564324/}}{Inflammatory Breast Cancer} (StatPearls / NCBI Bookshelf),
\href{\detokenize{https://www.ncbi.nlm.nih.gov/books/NBK604215/}}{Interpretation of Blood Clotting Studies and Values (PT, PTT, aPTT, INR, Anti-Factor Xa, D-Dimer)} (StatPearls / NCBI Bookshelf),
\href{\detokenize{https://www.ncbi.nlm.nih.gov/books/NBK538191/}}{Intestinal Perforation (Archived)} (StatPearls / NCBI Bookshelf),
\href{\detokenize{https://www.ncbi.nlm.nih.gov/books/NBK560764/}}{Intracranial Hypotension} (StatPearls / NCBI Bookshelf),
\href{\detokenize{https://www.ncbi.nlm.nih.gov/books/NBK442031/}}{Intramedullary Spinal Cord Tumors} (StatPearls / NCBI Bookshelf),
\href{\detokenize{https://www.ncbi.nlm.nih.gov/books/NBK587356/}}{Intravitreal Implants} (StatPearls / NCBI Bookshelf),
\href{\detokenize{https://www.ncbi.nlm.nih.gov/books/NBK554578/}}{Invasive Lobular Carcinoma} (StatPearls / NCBI Bookshelf),
\href{\detokenize{https://www.ncbi.nlm.nih.gov/books/NBK559283/}}{Iodine-131 Uptake Study} (StatPearls / NCBI Bookshelf),
\href{\detokenize{https://www.ncbi.nlm.nih.gov/books/NBK499997/}}{Ischemic Stroke} (StatPearls / NCBI Bookshelf),
\href{\detokenize{https://www.ncbi.nlm.nih.gov/books/NBK1125/}}{Junctional Epidermolysis Bullosa} (GeneReviews / NCBI Bookshelf),
\href{\detokenize{https://www.ncbi.nlm.nih.gov/books/NBK507715/}}{Junctional Rhythm} (StatPearls / NCBI Bookshelf),
\href{\detokenize{https://www.ncbi.nlm.nih.gov/books/NBK534236/}}{Juvenile Dermatomyositis} (StatPearls / NCBI Bookshelf),
\href{\detokenize{https://www.ncbi.nlm.nih.gov/books/NBK526103/}}{Juvenile Xanthogranuloma} (StatPearls / NCBI Bookshelf),
\href{\detokenize{https://www.ncbi.nlm.nih.gov/books/NBK499931/}}{Keratoacanthoma} (StatPearls / NCBI Bookshelf),
\href{\detokenize{https://www.ncbi.nlm.nih.gov/books/NBK542279/}}{Keratoconjunctivitis} (StatPearls / NCBI Bookshelf),
\href{\detokenize{https://www.ncbi.nlm.nih.gov/books/NBK541087/}}{Ketamine Toxicity} (StatPearls / NCBI Bookshelf),
\href{\detokenize{https://www.ncbi.nlm.nih.gov/books/NBK519004/}}{Klebsiella Pneumonia} (StatPearls / NCBI Bookshelf),
\href{\detokenize{https://www.ncbi.nlm.nih.gov/books/NBK606096/}}{Laboratory Evaluation of Immune Hemolytic Anemias} (StatPearls / NCBI Bookshelf),
\href{\detokenize{https://www.ncbi.nlm.nih.gov/books/NBK470202/}}{Lactic Acidosis} (StatPearls / NCBI Bookshelf),
\href{\detokenize{https://www.ncbi.nlm.nih.gov/books/NBK430885/}}{Langerhans Cell Histiocytosis} (StatPearls / NCBI Bookshelf),
\href{\detokenize{https://www.ncbi.nlm.nih.gov/books/NBK537228/}}{Lateral Wall Myocardial Infarction} (StatPearls / NCBI Bookshelf),
\href{\detokenize{https://www.ncbi.nlm.nih.gov/books/NBK482167/}}{Left Bundle Branch Block} (StatPearls / NCBI Bookshelf),
\href{\detokenize{https://www.ncbi.nlm.nih.gov/books/NBK559307/}}{Leprosy} (StatPearls / NCBI Bookshelf),
\href{\detokenize{https://www.ncbi.nlm.nih.gov/books/NBK541136/}}{Leukemia Cutis} (StatPearls / NCBI Bookshelf),
\href{\detokenize{https://www.ncbi.nlm.nih.gov/books/NBK482159/}}{Leukocytoclastic Vasculitis} (StatPearls / NCBI Bookshelf),
\href{\detokenize{https://www.ncbi.nlm.nih.gov/books/NBK526126/}}{Lichen Planus} (StatPearls / NCBI Bookshelf),
\href{\detokenize{https://www.ncbi.nlm.nih.gov/books/NBK594262/}}{Lipodermatosclerosis} (StatPearls / NCBI Bookshelf),
\href{\detokenize{https://www.ncbi.nlm.nih.gov/books/NBK554577/}}{Lipoid Pneumonia} (StatPearls / NCBI Bookshelf),
\href{\detokenize{https://www.ncbi.nlm.nih.gov/books/NBK538265/}}{Liposarcoma} (StatPearls / NCBI Bookshelf),
\href{\detokenize{https://www.ncbi.nlm.nih.gov/books/NBK482230/}}{Lisinopril} (StatPearls / NCBI Bookshelf),
\href{\detokenize{https://www.ncbi.nlm.nih.gov/books/NBK534838/}}{Listeria monocytogenes Infection (Listeriosis)} (StatPearls / NCBI Bookshelf),
\href{\detokenize{https://www.ncbi.nlm.nih.gov/books/NBK538230/}}{Liver Abscess} (StatPearls / NCBI Bookshelf),
\href{\detokenize{https://www.ncbi.nlm.nih.gov/books/NBK553118/}}{Liver Metastasis} (StatPearls / NCBI Bookshelf),
\href{\detokenize{https://www.ncbi.nlm.nih.gov/books/NBK526106/}}{Liver Toxicity} (StatPearls / NCBI Bookshelf),
\href{\detokenize{https://www.ncbi.nlm.nih.gov/books/NBK441860/}}{Long QT Syndrome} (StatPearls / NCBI Bookshelf),
\href{\detokenize{https://www.ncbi.nlm.nih.gov/books/NBK519578/}}{Lung Adenocarcinoma} (StatPearls / NCBI Bookshelf),
\href{\detokenize{https://www.ncbi.nlm.nih.gov/books/NBK482357/}}{Lung Cancer} (StatPearls / NCBI Bookshelf),
\href{\detokenize{https://www.ncbi.nlm.nih.gov/books/NBK560826/}}{Lymphoma} (StatPearls / NCBI Bookshelf),
\href{\detokenize{https://www.ncbi.nlm.nih.gov/books/NBK513356/}}{Lymphoplasmacytic Lymphoma} (StatPearls / NCBI Bookshelf),
\href{\detokenize{https://www.ncbi.nlm.nih.gov/books/NBK560786/}}{Macrocephaly} (StatPearls / NCBI Bookshelf),
\href{\detokenize{https://www.ncbi.nlm.nih.gov/books/NBK560545/}}{Macroglossia} (StatPearls / NCBI Bookshelf),
\href{\detokenize{https://www.ncbi.nlm.nih.gov/books/NBK576396/}}{Macular Edema} (StatPearls / NCBI Bookshelf),
\href{\detokenize{https://www.ncbi.nlm.nih.gov/books/NBK564348/}}{Malakoplakia} (StatPearls / NCBI Bookshelf),
\href{\detokenize{https://www.ncbi.nlm.nih.gov/books/NBK482423/}}{Malignancy-Related Hypercalcemia} (StatPearls / NCBI Bookshelf),
\href{\detokenize{https://www.ncbi.nlm.nih.gov/books/NBK470409/}}{Malignant Melanoma} (StatPearls / NCBI Bookshelf),
\href{\detokenize{https://www.ncbi.nlm.nih.gov/books/NBK560590/}}{Medial Medullary Syndrome} (StatPearls / NCBI Bookshelf),
\href{\detokenize{https://www.ncbi.nlm.nih.gov/books/NBK470451/}}{Melanocytic Nevi} (StatPearls / NCBI Bookshelf),
\href{\detokenize{https://www.ncbi.nlm.nih.gov/books/NBK459367/}}{Melanoma Pathology} (StatPearls / NCBI Bookshelf),
\href{\detokenize{https://www.ncbi.nlm.nih.gov/books/NBK562174/}}{Meningocele} (StatPearls / NCBI Bookshelf),
\href{\detokenize{https://www.ncbi.nlm.nih.gov/books/NBK513354/}}{Mesenteric Artery Ischemia (Archived)} (StatPearls / NCBI Bookshelf),
\href{\detokenize{https://www.ncbi.nlm.nih.gov/books/NBK470358/}}{Metastatic Melanoma} (StatPearls / NCBI Bookshelf),
\href{\detokenize{https://www.ncbi.nlm.nih.gov/books/NBK174452/}}{Microcephaly-Capillary Malformation Syndrome} (GeneReviews / NCBI Bookshelf),
\href{\detokenize{https://www.ncbi.nlm.nih.gov/books/NBK448108/}}{Middle Ear Cholesteatoma} (StatPearls / NCBI Bookshelf),
\href{\detokenize{https://www.ncbi.nlm.nih.gov/books/NBK507880/}}{Monoclonal Gammopathy of Undetermined Significance} (StatPearls / NCBI Bookshelf),
\href{\detokenize{https://www.ncbi.nlm.nih.gov/books/NBK580490/}}{Morning Glory Syndrome} (StatPearls / NCBI Bookshelf),
\href{\detokenize{https://www.ncbi.nlm.nih.gov/books/NBK544364/}}{Mucormycosis} (StatPearls / NCBI Bookshelf),
\href{\detokenize{https://www.ncbi.nlm.nih.gov/books/NBK430906/}}{Mycobacterium kansasii Infection (Archived)} (StatPearls / NCBI Bookshelf),
\href{\detokenize{https://www.ncbi.nlm.nih.gov/books/NBK441883/}}{Mycobacterium marinum Infection (Archived)} (StatPearls / NCBI Bookshelf),
\href{\detokenize{https://www.ncbi.nlm.nih.gov/books/NBK519572/}}{Mycosis Fungoides} (StatPearls / NCBI Bookshelf),
\href{\detokenize{https://www.ncbi.nlm.nih.gov/books/NBK534126/}}{Myelodysplastic Syndrome} (StatPearls / NCBI Bookshelf),
\href{\detokenize{https://www.ncbi.nlm.nih.gov/books/NBK562290/}}{Myopathy} (StatPearls / NCBI Bookshelf),
\href{\detokenize{https://www.ncbi.nlm.nih.gov/books/NBK534776/}}{Myopericarditis} (StatPearls / NCBI Bookshelf),
\href{\detokenize{https://www.ncbi.nlm.nih.gov/books/NBK563127/}}{Myopic Foveoschisis} (StatPearls / NCBI Bookshelf),
\href{\detokenize{https://www.ncbi.nlm.nih.gov/books/NBK459170/}}{Neck Abscess} (StatPearls / NCBI Bookshelf),
\href{\detokenize{https://www.ncbi.nlm.nih.gov/books/NBK532872/}}{Necrolytic Migratory Erythema} (StatPearls / NCBI Bookshelf),
\href{\detokenize{https://www.ncbi.nlm.nih.gov/books/NBK430756/}}{Necrotizing Fasciitis} (StatPearls / NCBI Bookshelf),
\href{\detokenize{https://www.ncbi.nlm.nih.gov/books/NBK535415/}}{Neonatal Brain Tumors} (StatPearls / NCBI Bookshelf),
\href{\detokenize{https://www.ncbi.nlm.nih.gov/books/NBK587347/}}{Neonatal MIS-C} (StatPearls / NCBI Bookshelf),
\href{\detokenize{https://www.ncbi.nlm.nih.gov/books/NBK525993/}}{Neuroanatomy, Hypothalamus} (StatPearls / NCBI Bookshelf),
\href{\detokenize{https://www.ncbi.nlm.nih.gov/books/NBK539707/}}{Neurofibroma} (StatPearls / NCBI Bookshelf),
\href{\detokenize{https://www.ncbi.nlm.nih.gov/books/NBK534768/}}{Neurosarcoidosis} (StatPearls / NCBI Bookshelf),
\href{\detokenize{https://www.ncbi.nlm.nih.gov/books/NBK540979/}}{Neurosyphilis} (StatPearls / NCBI Bookshelf),
\href{\detokenize{https://www.ncbi.nlm.nih.gov/books/NBK507702/}}{Neutropenia} (StatPearls / NCBI Bookshelf),
\href{\detokenize{https://www.ncbi.nlm.nih.gov/books/NBK441903/}}{Nevus Comedonicus} (StatPearls / NCBI Bookshelf),
\href{\detokenize{https://www.ncbi.nlm.nih.gov/books/NBK559328/}}{Non-Hodgkin Lymphoma} (StatPearls / NCBI Bookshelf),
\href{\detokenize{https://www.ncbi.nlm.nih.gov/books/NBK568754/}}{Nonseminomatous Testicular Tumors} (StatPearls / NCBI Bookshelf),
\href{\detokenize{https://www.ncbi.nlm.nih.gov/books/NBK536928/}}{Nonviral Myocarditis} (StatPearls / NCBI Bookshelf),
\href{\detokenize{https://www.ncbi.nlm.nih.gov/books/NBK1124/}}{Noonan Syndrome} (GeneReviews / NCBI Bookshelf),
\href{\detokenize{https://www.ncbi.nlm.nih.gov/books/NBK582144/}}{Ocular Hypotony} (StatPearls / NCBI Bookshelf),
\href{\detokenize{https://www.ncbi.nlm.nih.gov/books/NBK551647/}}{Ocular Melanoma} (StatPearls / NCBI Bookshelf),
\href{\detokenize{https://www.ncbi.nlm.nih.gov/books/NBK560738/}}{Oliguria (Archived)} (StatPearls / NCBI Bookshelf),
\href{\detokenize{https://www.ncbi.nlm.nih.gov/books/NBK513338/}}{Omphalitis} (StatPearls / NCBI Bookshelf),
\href{\detokenize{https://www.ncbi.nlm.nih.gov/books/NBK441853/}}{Onychomycosis} (StatPearls / NCBI Bookshelf),
\href{\detokenize{https://www.ncbi.nlm.nih.gov/books/NBK556093/}}{Ophthalmic Manifestations of Coronavirus (COVID-19)} (StatPearls / NCBI Bookshelf),
\href{\detokenize{https://www.ncbi.nlm.nih.gov/books/NBK580547/}}{Optic Disc Drusen} (StatPearls / NCBI Bookshelf),
\href{\detokenize{https://www.ncbi.nlm.nih.gov/books/NBK532877/}}{Optic Nerve Coloboma} (StatPearls / NCBI Bookshelf),
\href{\detokenize{https://www.ncbi.nlm.nih.gov/books/NBK557853/}}{Optic Neuritis} (StatPearls / NCBI Bookshelf),
\href{\detokenize{https://www.ncbi.nlm.nih.gov/books/NBK578201/}}{Oral Lichen Planus} (StatPearls / NCBI Bookshelf),
\href{\detokenize{https://www.ncbi.nlm.nih.gov/books/NBK553149/}}{Pacemaker Malfunction} (StatPearls / NCBI Bookshelf),
\href{\detokenize{https://www.ncbi.nlm.nih.gov/books/NBK1280/}}{Pachyonychia Congenita} (GeneReviews / NCBI Bookshelf),
\href{\detokenize{https://www.ncbi.nlm.nih.gov/books/NBK560871/}}{Pancreatic Fistula} (StatPearls / NCBI Bookshelf),
\href{\detokenize{https://www.ncbi.nlm.nih.gov/books/NBK549834/}}{Paraganglioma} (StatPearls / NCBI Bookshelf),
\href{\detokenize{https://www.ncbi.nlm.nih.gov/books/NBK519038/}}{Parathyroid Carcinoma} (StatPearls / NCBI Bookshelf),
\href{\detokenize{https://www.ncbi.nlm.nih.gov/books/NBK470193/}}{Parkinson Disease} (StatPearls / NCBI Bookshelf),
\href{\detokenize{https://www.ncbi.nlm.nih.gov/books/NBK542224/}}{Parkinsonism} (StatPearls / NCBI Bookshelf),
\href{\detokenize{https://www.ncbi.nlm.nih.gov/books/NBK507699/}}{Paroxysmal Supraventricular Tachycardia} (StatPearls / NCBI Bookshelf),
\href{\detokenize{https://www.ncbi.nlm.nih.gov/books/NBK482245/}}{Parvovirus B19 Infection} (StatPearls / NCBI Bookshelf),
\href{\detokenize{https://www.ncbi.nlm.nih.gov/books/NBK493151/}}{Patent Foramen Ovale} (StatPearls / NCBI Bookshelf),
\href{\detokenize{https://www.ncbi.nlm.nih.gov/books/NBK557723/}}{Patent Urachus} (StatPearls / NCBI Bookshelf),
\href{\detokenize{https://www.ncbi.nlm.nih.gov/books/NBK585106/}}{Pediatric Dyslipidemia} (StatPearls / NCBI Bookshelf),
\href{\detokenize{https://www.ncbi.nlm.nih.gov/books/NBK499829/}}{Pemphigus Foliaceus} (StatPearls / NCBI Bookshelf),
\href{\detokenize{https://www.ncbi.nlm.nih.gov/books/NBK482415/}}{Pemphigus Herpetiformis} (StatPearls / NCBI Bookshelf),
\href{\detokenize{https://www.ncbi.nlm.nih.gov/books/NBK545229/}}{Pemphigus Vegetans} (StatPearls / NCBI Bookshelf),
\href{\detokenize{https://www.ncbi.nlm.nih.gov/books/NBK560860/}}{Pemphigus Vulgaris} (StatPearls / NCBI Bookshelf),
\href{\detokenize{https://www.ncbi.nlm.nih.gov/books/NBK431089/}}{Pericardial Effusion} (StatPearls / NCBI Bookshelf),
\href{\detokenize{https://www.ncbi.nlm.nih.gov/books/NBK431080/}}{Pericarditis} (StatPearls / NCBI Bookshelf),
\href{\detokenize{https://www.ncbi.nlm.nih.gov/books/NBK563221/}}{Perilymphatic Fistula} (StatPearls / NCBI Bookshelf),
\href{\detokenize{https://www.ncbi.nlm.nih.gov/books/NBK562301/}}{Peripheral T-Cell Lymphoma} (StatPearls / NCBI Bookshelf),
\href{\detokenize{https://www.ncbi.nlm.nih.gov/books/NBK589700/}}{Pheochromocytoma} (StatPearls / NCBI Bookshelf),
\href{\detokenize{https://www.ncbi.nlm.nih.gov/books/NBK500031/}}{Physiology, Adrenocorticotropic Hormone (ACTH)} (StatPearls / NCBI Bookshelf),
\href{\detokenize{https://www.ncbi.nlm.nih.gov/books/NBK535438/}}{Physiology, Liver} (StatPearls / NCBI Bookshelf),
\href{\detokenize{https://www.ncbi.nlm.nih.gov/books/NBK538532/}}{Physiology, Tyrosine Kinase Receptors} (StatPearls / NCBI Bookshelf),
\href{\detokenize{https://www.ncbi.nlm.nih.gov/books/NBK519562/}}{Pigmented Purpuric Dermatosis} (StatPearls / NCBI Bookshelf),
\href{\detokenize{https://www.ncbi.nlm.nih.gov/books/NBK554451/}}{Pituitary Adenoma} (StatPearls / NCBI Bookshelf),
\href{\detokenize{https://www.ncbi.nlm.nih.gov/books/NBK585135/}}{Pityriasis Lichenoides Et Varioliformis Acuta (PLEVA)} (StatPearls / NCBI Bookshelf),
\href{\detokenize{https://www.ncbi.nlm.nih.gov/books/NBK482436/}}{Pityriasis Rubra Pilaris} (StatPearls / NCBI Bookshelf),
\href{\detokenize{https://www.ncbi.nlm.nih.gov/books/NBK430879/}}{Plaque Psoriasis} (StatPearls / NCBI Bookshelf),
\href{\detokenize{https://www.ncbi.nlm.nih.gov/books/NBK532975/}}{Plasmablastic Lymphoma} (StatPearls / NCBI Bookshelf),
\href{\detokenize{https://www.ncbi.nlm.nih.gov/books/NBK448189/}}{Pleural Effusion} (StatPearls / NCBI Bookshelf),
\href{\detokenize{https://www.ncbi.nlm.nih.gov/books/NBK526081/}}{Polycythemia} (StatPearls / NCBI Bookshelf),
\href{\detokenize{https://www.ncbi.nlm.nih.gov/books/NBK532290/}}{Porokeratosis} (StatPearls / NCBI Bookshelf),
\href{\detokenize{https://www.ncbi.nlm.nih.gov/books/NBK507718/}}{Portal Hypertension} (StatPearls / NCBI Bookshelf),
\href{\detokenize{https://www.ncbi.nlm.nih.gov/books/NBK547713/}}{Premature Ventricular Complex} (StatPearls / NCBI Bookshelf),
\href{\detokenize{https://www.ncbi.nlm.nih.gov/books/NBK430776/}}{Prinzmetal Angina (Archived)} (StatPearls / NCBI Bookshelf),
\href{\detokenize{https://www.ncbi.nlm.nih.gov/books/NBK470550/}}{Prostate Cancer} (StatPearls / NCBI Bookshelf),
\href{\detokenize{https://www.ncbi.nlm.nih.gov/books/NBK599559/}}{Prurigo Pigmentosa} (StatPearls / NCBI Bookshelf),
\href{\detokenize{https://www.ncbi.nlm.nih.gov/books/NBK65707/}}{Pseudohypoaldosteronism Type II} (GeneReviews / NCBI Bookshelf),
\href{\detokenize{https://www.ncbi.nlm.nih.gov/books/NBK470319/}}{Pseudomembranous Colitis (Archived)} (StatPearls / NCBI Bookshelf),
\href{\detokenize{https://www.ncbi.nlm.nih.gov/books/NBK538278/}}{Pulmonary Hemorrhage} (StatPearls / NCBI Bookshelf),
\href{\detokenize{https://www.ncbi.nlm.nih.gov/books/NBK532314/}}{Pulmonary Sequestration} (StatPearls / NCBI Bookshelf),
\href{\detokenize{https://www.ncbi.nlm.nih.gov/books/NBK554467/}}{Pulseless Ventricular Tachycardia (Archived)} (StatPearls / NCBI Bookshelf),
\href{\detokenize{https://www.ncbi.nlm.nih.gov/books/NBK537002/}}{Pustular Psoriasis (Archived)} (StatPearls / NCBI Bookshelf),
\href{\detokenize{https://www.ncbi.nlm.nih.gov/books/NBK556095/}}{Q Fever} (StatPearls / NCBI Bookshelf),
\href{\detokenize{https://www.ncbi.nlm.nih.gov/books/NBK559295/}}{Radiation Proctitis} (StatPearls / NCBI Bookshelf),
\href{\detokenize{https://www.ncbi.nlm.nih.gov/books/NBK557430/}}{Rapidly Progressive Glomerulonephritis} (StatPearls / NCBI Bookshelf),
\href{\detokenize{https://www.ncbi.nlm.nih.gov/books/NBK563143/}}{Rectal Bleeding} (StatPearls / NCBI Bookshelf),
\href{\detokenize{https://www.ncbi.nlm.nih.gov/books/NBK459372/}}{Recurrent Acute Rhinosinusitis} (StatPearls / NCBI Bookshelf),
\href{\detokenize{https://www.ncbi.nlm.nih.gov/books/NBK538333/}}{Relapsing Malaria} (StatPearls / NCBI Bookshelf),
\href{\detokenize{https://www.ncbi.nlm.nih.gov/books/NBK534239/}}{REM Sleep Behavior Disorder (Archived)} (StatPearls / NCBI Bookshelf),
\href{\detokenize{https://www.ncbi.nlm.nih.gov/books/NBK585104/}}{Renal Angiomyolipoma} (StatPearls / NCBI Bookshelf),
\href{\detokenize{https://www.ncbi.nlm.nih.gov/books/NBK567761/}}{Renal Mass} (StatPearls / NCBI Bookshelf),
\href{\detokenize{https://www.ncbi.nlm.nih.gov/books/NBK519044/}}{Renal Tubular Acidosis} (StatPearls / NCBI Bookshelf),
\href{\detokenize{https://www.ncbi.nlm.nih.gov/books/NBK482430/}}{Respiratory Acidosis} (StatPearls / NCBI Bookshelf),
\href{\detokenize{https://www.ncbi.nlm.nih.gov/books/NBK430878/}}{Restless Legs Syndrome} (StatPearls / NCBI Bookshelf),
\href{\detokenize{https://www.ncbi.nlm.nih.gov/books/NBK448168/}}{Rhabdomyolysis} (StatPearls / NCBI Bookshelf),
\href{\detokenize{https://www.ncbi.nlm.nih.gov/books/NBK507721/}}{Rhabdomyosarcoma} (StatPearls / NCBI Bookshelf),
\href{\detokenize{https://www.ncbi.nlm.nih.gov/books/NBK557429/}}{Rhino-Orbital Cerebral Mucormycosis (Archived)} (StatPearls / NCBI Bookshelf),
\href{\detokenize{https://www.ncbi.nlm.nih.gov/books/NBK507872/}}{Right Bundle Branch Block} (StatPearls / NCBI Bookshelf),
\href{\detokenize{https://www.ncbi.nlm.nih.gov/books/NBK560532/}}{Schamberg Disease} (StatPearls / NCBI Bookshelf),
\href{\detokenize{https://www.ncbi.nlm.nih.gov/books/NBK554434/}}{Schistosomiasis} (StatPearls / NCBI Bookshelf),
\href{\detokenize{https://www.ncbi.nlm.nih.gov/books/NBK539864/}}{Schizophrenia} (StatPearls / NCBI Bookshelf),
\href{\detokenize{https://www.ncbi.nlm.nih.gov/books/NBK537335/}}{Scleroderma} (StatPearls / NCBI Bookshelf),
\href{\detokenize{https://www.ncbi.nlm.nih.gov/books/NBK545285/}}{Seborrheic Keratosis} (StatPearls / NCBI Bookshelf),
\href{\detokenize{https://www.ncbi.nlm.nih.gov/books/NBK430765/}}{Seizure} (StatPearls / NCBI Bookshelf),
\href{\detokenize{https://www.ncbi.nlm.nih.gov/books/NBK565860/}}{Sensorineural Hearing Loss} (StatPearls / NCBI Bookshelf),
\href{\detokenize{https://www.ncbi.nlm.nih.gov/books/NBK537011/}}{Sinus Arrhythmia} (StatPearls / NCBI Bookshelf),
\href{\detokenize{https://www.ncbi.nlm.nih.gov/books/NBK544253/}}{Sinus Node Dysfunction} (StatPearls / NCBI Bookshelf),
\href{\detokenize{https://www.ncbi.nlm.nih.gov/books/NBK448079/}}{Small Bowel Obstruction} (StatPearls / NCBI Bookshelf),
\href{\detokenize{https://www.ncbi.nlm.nih.gov/books/NBK482458/}}{Small Cell Lung Cancer} (StatPearls / NCBI Bookshelf),
\href{\detokenize{https://www.ncbi.nlm.nih.gov/books/NBK538426/}}{Soft Tissue Clear Cell Sarcoma} (StatPearls / NCBI Bookshelf),
\href{\detokenize{https://www.ncbi.nlm.nih.gov/books/NBK557604/}}{Spinal Cord Compression} (StatPearls / NCBI Bookshelf),
\href{\detokenize{https://www.ncbi.nlm.nih.gov/books/NBK545185/}}{Spinal Cord Infarction} (StatPearls / NCBI Bookshelf),
\href{\detokenize{https://www.ncbi.nlm.nih.gov/books/NBK582143/}}{Spontaneous Coronary Artery Dissection} (StatPearls / NCBI Bookshelf),
\href{\detokenize{https://www.ncbi.nlm.nih.gov/books/NBK559066/}}{Spontaneous Intracranial Hypotension (Archived)} (StatPearls / NCBI Bookshelf),
\href{\detokenize{https://www.ncbi.nlm.nih.gov/books/NBK613288/}}{Steatocystoma} (StatPearls / NCBI Bookshelf),
\href{\detokenize{https://www.ncbi.nlm.nih.gov/books/NBK436024/}}{Strongyloidiasis} (StatPearls / NCBI Bookshelf),
\href{\detokenize{https://www.ncbi.nlm.nih.gov/books/NBK430775/}}{Strongyloidiasis (Archived)} (StatPearls / NCBI Bookshelf),
\href{\detokenize{https://www.ncbi.nlm.nih.gov/books/NBK441958/}}{Subarachnoid Hemorrhage} (StatPearls / NCBI Bookshelf),
\href{\detokenize{https://www.ncbi.nlm.nih.gov/books/NBK542192/}}{Subcutaneous Emphysema (Archived)} (StatPearls / NCBI Bookshelf),
\href{\detokenize{https://www.ncbi.nlm.nih.gov/books/NBK532970/}}{Subdural Hematoma} (StatPearls / NCBI Bookshelf),
\href{\detokenize{https://www.ncbi.nlm.nih.gov/books/NBK482480/}}{Subungual Melanoma} (StatPearls / NCBI Bookshelf),
\href{\detokenize{https://www.ncbi.nlm.nih.gov/books/NBK557687/}}{Suction Drains} (StatPearls / NCBI Bookshelf),
\href{\detokenize{https://www.ncbi.nlm.nih.gov/books/NBK441981/}}{Superior Vena Cava Syndrome} (StatPearls / NCBI Bookshelf),
\href{\detokenize{https://www.ncbi.nlm.nih.gov/books/NBK441972/}}{Supraventricular Tachycardia} (StatPearls / NCBI Bookshelf),
\href{\detokenize{https://www.ncbi.nlm.nih.gov/books/NBK431050/}}{Sweet Syndrome} (StatPearls / NCBI Bookshelf),
\href{\detokenize{https://www.ncbi.nlm.nih.gov/books/NBK442006/}}{Syncope} (StatPearls / NCBI Bookshelf),
\href{\detokenize{https://www.ncbi.nlm.nih.gov/books/NBK603740/}}{Syringoma} (StatPearls / NCBI Bookshelf),
\href{\detokenize{https://www.ncbi.nlm.nih.gov/books/NBK535405/}}{Systemic Lupus Erythematosus} (StatPearls / NCBI Bookshelf),
\href{\detokenize{https://www.ncbi.nlm.nih.gov/books/NBK430875/}}{Systemic Sclerosis (Scleroderma)} (StatPearls / NCBI Bookshelf),
\href{\detokenize{https://www.ncbi.nlm.nih.gov/books/NBK541000/}}{T-Cell Prolymphocytic Leukemia} (StatPearls / NCBI Bookshelf),
\href{\detokenize{https://www.ncbi.nlm.nih.gov/books/NBK470397/}}{Temporal Artery Biopsy} (StatPearls / NCBI Bookshelf),
\href{\detokenize{https://www.ncbi.nlm.nih.gov/books/NBK563159/}}{Testicular Cancer} (StatPearls / NCBI Bookshelf),
\href{\detokenize{https://www.ncbi.nlm.nih.gov/books/NBK545199/}}{Third-Degree Atrioventricular Block} (StatPearls / NCBI Bookshelf),
\href{\detokenize{https://www.ncbi.nlm.nih.gov/books/NBK554567/}}{Thoracic Aorta Aneurysm} (StatPearls / NCBI Bookshelf),
\href{\detokenize{https://www.ncbi.nlm.nih.gov/books/NBK430721/}}{Thrombotic Thrombocytopenic Purpura} (StatPearls / NCBI Bookshelf),
\href{\detokenize{https://www.ncbi.nlm.nih.gov/books/NBK559291/}}{Thymoma} (StatPearls / NCBI Bookshelf),
\href{\detokenize{https://www.ncbi.nlm.nih.gov/books/NBK482320/}}{Tilt Table} (StatPearls / NCBI Bookshelf),
\href{\detokenize{https://www.ncbi.nlm.nih.gov/books/NBK544360/}}{Tinea Corporis} (StatPearls / NCBI Bookshelf),
\href{\detokenize{https://www.ncbi.nlm.nih.gov/books/NBK559048/}}{Tinea Manuum} (StatPearls / NCBI Bookshelf),
\href{\detokenize{https://www.ncbi.nlm.nih.gov/books/NBK482500/}}{Tinea Versicolor} (StatPearls / NCBI Bookshelf),
\href{\detokenize{https://www.ncbi.nlm.nih.gov/books/NBK499958/}}{Tourette Syndrome and Other Tic Disorders} (StatPearls / NCBI Bookshelf),
\href{\detokenize{https://www.ncbi.nlm.nih.gov/books/NBK482505/}}{Tracheoinnominate Fistula} (StatPearls / NCBI Bookshelf),
\href{\detokenize{https://www.ncbi.nlm.nih.gov/books/NBK555919/}}{Tracheostomy Tube Change} (StatPearls / NCBI Bookshelf),
\href{\detokenize{https://www.ncbi.nlm.nih.gov/books/NBK562259/}}{Trench Fever} (StatPearls / NCBI Bookshelf),
\href{\detokenize{https://www.ncbi.nlm.nih.gov/books/NBK482477/}}{Trichosporonosis} (StatPearls / NCBI Bookshelf),
\href{\detokenize{https://www.ncbi.nlm.nih.gov/books/NBK1220/}}{Tuberous Sclerosis Complex} (GeneReviews / NCBI Bookshelf),
\href{\detokenize{https://www.ncbi.nlm.nih.gov/books/NBK557887/}}{Tympanic Membrane Perforation} (StatPearls / NCBI Bookshelf),
\href{\detokenize{https://www.ncbi.nlm.nih.gov/books/NBK459282/}}{Ulcerative Colitis} (StatPearls / NCBI Bookshelf),
\href{\detokenize{https://www.ncbi.nlm.nih.gov/books/NBK442000/}}{Unstable Angina} (StatPearls / NCBI Bookshelf),
\href{\detokenize{https://www.ncbi.nlm.nih.gov/books/NBK562158/}}{Uveitic Macular Edema} (StatPearls / NCBI Bookshelf),
\href{\detokenize{https://www.ncbi.nlm.nih.gov/books/NBK540993/}}{Uveitis} (StatPearls / NCBI Bookshelf),
\href{\detokenize{https://www.ncbi.nlm.nih.gov/books/NBK545186/}}{Vasculitis} (StatPearls / NCBI Bookshelf),
\href{\detokenize{https://www.ncbi.nlm.nih.gov/books/NBK430975/}}{Venous Insufficiency} (StatPearls / NCBI Bookshelf),
\href{\detokenize{https://www.ncbi.nlm.nih.gov/books/NBK567802/}}{Venous Leg Ulcer} (StatPearls / NCBI Bookshelf),
\href{\detokenize{https://www.ncbi.nlm.nih.gov/books/NBK537120/}}{Ventricular Fibrillation} (StatPearls / NCBI Bookshelf),
\href{\detokenize{https://www.ncbi.nlm.nih.gov/books/NBK532954/}}{Ventricular Tachycardia} (StatPearls / NCBI Bookshelf),
\href{\detokenize{https://www.ncbi.nlm.nih.gov/books/NBK532256/}}{Vertebral Osteomyelitis} (StatPearls / NCBI Bookshelf),
\href{\detokenize{https://www.ncbi.nlm.nih.gov/books/NBK614471/}}{VEXAS Syndrome} (GeneReviews / NCBI Bookshelf),
\href{\detokenize{https://www.ncbi.nlm.nih.gov/books/NBK470162/}}{Viral Encephalitis} (StatPearls / NCBI Bookshelf),
\href{\detokenize{https://www.ncbi.nlm.nih.gov/books/NBK554549/}}{Viral Hepatitis} (StatPearls / NCBI Bookshelf),
\href{\detokenize{https://www.ncbi.nlm.nih.gov/books/NBK459259/}}{Viral Myocarditis} (StatPearls / NCBI Bookshelf),
\href{\detokenize{https://www.ncbi.nlm.nih.gov/books/NBK513286/}}{Viral Pneumonia} (StatPearls / NCBI Bookshelf),
\href{\detokenize{https://www.ncbi.nlm.nih.gov/books/NBK441923/}}{Vitamin B12 Deficiency} (StatPearls / NCBI Bookshelf),
\href{\detokenize{https://www.ncbi.nlm.nih.gov/books/NBK493187/}}{Vitamin C Deficiency} (StatPearls / NCBI Bookshelf),
\href{\detokenize{https://www.ncbi.nlm.nih.gov/books/NBK559149/}}{Vitiligo} (StatPearls / NCBI Bookshelf),
\href{\detokenize{https://www.ncbi.nlm.nih.gov/books/NBK532294/}}{Wells Syndrome} (StatPearls / NCBI Bookshelf),
\href{\detokenize{https://www.ncbi.nlm.nih.gov/books/NBK430729/}}{Wernicke-Korsakoff Syndrome (Archived)} (StatPearls / NCBI Bookshelf),
\href{\detokenize{https://www.ncbi.nlm.nih.gov/books/NBK441937/}}{Whipple Disease} (StatPearls / NCBI Bookshelf),
\href{\detokenize{https://www.ncbi.nlm.nih.gov/books/NBK551712/}}{Wound Dehiscence} (StatPearls / NCBI Bookshelf),
\href{\detokenize{https://www.ncbi.nlm.nih.gov/books/NBK1381}}{Aicardi Syndrome} (NCBI Bookshelf),
\href{\detokenize{https://pmc.ncbi.nlm.nih.gov/articles/PMC10158123}}{EANO guideline on rational molecular testing of gliomas, glioneuronal, and neuronal tumors in adults for targeted therapy selection} (Neuro-oncology),
\href{\detokenize{https://pmc.ncbi.nlm.nih.gov/articles/PMC7904519}}{EANO guidelines on the diagnosis and treatment of diffuse gliomas of adulthood} (Nature reviews. Clinical oncology),
\href{\detokenize{https://d56bochluxqnz.cloudfront.net/documents/EAU-EANM-ESTRO-ESUR-ISUP-SIOG-Guidelines-on-Prostate-Cancer-2025.pdf}}{EAU-EANM-ESTRO-ESUR-ISUP-SIOG Prostate Cancer Guidelines 2025} (European Association of Urology),
\href{\detokenize{https://pmc.ncbi.nlm.nih.gov/articles/PMC11889489}}{ESMO Clinical Practice Guideline interim update on the treatment of locally advanced oesophageal and oesophagogastric junction adenocarcinoma and metastatic squamous-cell carcinoma} (ESMO open),
\href{\detokenize{https://www.ncbi.nlm.nih.gov/books/NBK1335}}{FBN1-Related Marfan Syndrome} (NCBI Bookshelf),
\href{\detokenize{https://www.ncbi.nlm.nih.gov/books/NBK1279}}{Hypermobile Ehlers-Danlos Syndrome} (NCBI Bookshelf),
\href{\detokenize{https://pmc.ncbi.nlm.nih.gov/articles/PMC12456099}}{Large B-cell lymphoma (LBCL): EHA Clinical Practice Guidelines for diagnosis, treatment, and follow-up} (HemaSphere),
\href{\detokenize{https://pmc.ncbi.nlm.nih.gov/articles/PMC7861652}}{Multiple Myeloma: EHA-ESMO Clinical Practice Guidelines for Diagnosis, Treatment and Follow-up} (HemaSphere),
\href{\detokenize{https://www.ncbi.nlm.nih.gov/books/NBK114805}}{Rotor Syndrome} (NCBI Bookshelf),
\href{\detokenize{https://www.ncbi.nlm.nih.gov/books/NBK1512}}{Wilson Disease} (NCBI Bookshelf).